\documentclass{article}
\usepackage{iclr2027_conference,times}
\usepackage{amsmath,amssymb,booktabs,graphicx,microtype,xcolor}
\usepackage{amsthm}
\newtheorem{proposition}{Proposition}

\newcommand{\aye}{\checkmark}
\newcommand{\nay}{$\times$}

\usepackage[linesnumbered,ruled,vlined]{algorithm2e}
\usepackage{algorithmic}
\usepackage{booktabs}
\usepackage{tabularx}
\usepackage{enumitem}
\usepackage{multirow}
\usepackage{wrapfig}
\usepackage{caption}
\usepackage{url}

\iclrfinalcopy

\title{Thresholds, Not Normalization: A Homeostatic Spiking Layer at Parity Without the Overhead}
\author{Doo Seok Jeong\\
Division of Materials Science and Engineering\\
Department of Semiconductor Engineering\\
Hanyang University \\
Seoul 04763, Republic of Korea \\
\texttt{dooseokj@hanyang.ac.kr} \\
}

\begin{document}
\maketitle

\begin{abstract}
Spiking neural networks processing long event streams frequently rely on normalization to match input currents to a fixed firing threshold. During training, this reliance introduces batch reductions, square roots, and divisions at every timestep; at inference, per-timestep normalization folds into $T$ stored scale-and-shift pairs per neuron, and per-sample normalization cannot be folded at all. We propose adapting the threshold itself instead of the incoming current. We introduce HomeoLayer, a leaky integrate-and-fire layer featuring $\ell_2$-normalized weights, a per-feature affine transform, closed-form spike-probability gradients, and an end-to-end learned threshold controller. Pooling this controller over the batch or layer recovers the classic BatchNorm/LayerNorm dichotomy. At inference, HomeoLayer utilizes only additions and multiplications, stores no running statistics, and remains completely batch-independent. Across two architectures and four datasets (SHD, SSC, GSC, and N-MNIST), HomeoLayer achieves parity with per-timestep batch normalization while maintaining a fraction of the per-neuron state. Furthermore, learning the firing rate target eliminates the need for manual threshold tuning. Transplanting the controller into existing adaptive models (C-SiLIF and RadLIF) successfully replaces native normalization with a marginal accuracy cost. This work is open-sourced at \url{https://github.com/dooseokjeong/snn_homeolayer}.
\end{abstract}

\section{Introduction}
\label{sec:intro}

Spiking neural networks (SNNs) trained on long event streams routinely incorporate normalization layers. Spiking-specific formulations such as BNTT \citep{kim2021bntt} and tdBN \citep{zheng2021tdbn} operate on pre-synaptic currents, MPBN \citep{guo2023mpbn} normalizes the membrane potential directly, and state-of-the-art adaptive models on long-stream audio benchmarks---including RadLIF \citep{bittar2022radlif}, SiLIF, and C-SiLIF \citep{fabre2025silif}---all retain batch normalization in their canonical implementations.

Despite its ubiquity, normalization incurs computational and architectural penalties. Standard batch normalization and its temporal variants compute the mean and variance across the batch for every feature at every timestep during training. The persistence of these penalties at inference depends strictly on the variant:
\begin{itemize}[leftmargin=*]
    \item \textbf{Batch coupling:} While statistics are estimated from the batch, every sample's drive remains dependent on its batch mates. Frozen running statistics remove this coupling at inference for time-invariant BatchNorm, but it persists throughout training---a cost that on-chip and online learning algorithms must pay. Per-sample LayerNorm trades this batch coupling for a forced reduction over the layer at every step.
    \item \textbf{Floating-point arithmetic:} Calculating standard deviations and reciprocal scalings requires square root and division operations that intrinsic neuron dynamics never naturally require. Every variant incurs these costs during training; at inference, frozen statistics can fold into a scale and shift, whereas LayerNorm cannot be folded and incurs them at every step.
    \item \textbf{State overhead:} Maintaining temporal statistics creates severe memory pressure; BNTT, for example, maintains separate statistics at each timestep and, even once folded, requires storing a unique scale and shift pair per timestep, totaling $4T$ values per neuron.
\end{itemize}

Furthermore, static batch statistics can only be folded into synaptic weights at deployment if the parameters remain strictly time-invariant. Time-dependent variants require maintaining discrete copies of the affine parameters, and per-sample mechanisms like LayerNorm cannot be folded at all. These operational constraints clash directly with the architectural design principles of neuromorphic substrates like Loihi \citep{davies2018loihi,orchard2021loihi2}, TrueNorth \citep{merolla2014truenorth}, and SpiNNaker \citep{furber2014spinnaker,gonzalez2024spinnaker2}, which prioritize integer pipelines and lack dedicated floating-point hardware.

\textbf{Scope.} This work specifically addresses \emph{long event streams} and the SNN architectures dedicated to their processing. We evaluate models unrolled for up to hundreds of timesteps (e.g., on SHD, SSC, GSC, and N-MNIST), where temporal dispersion encodes the primary signal and networks must integrate evidence over long periods before reaching a decision. This continuous regime is fundamentally distinct from static-image conversions (e.g., ImageNet or CIFAR), which unroll across just a few steps as a quantization proxy. Because homeostatic threshold adaptation relies on empirical firing statistics, tasks unrolled for only a few steps leave the controller little temporal context to act upon; nevertheless, Appendix~\ref{app:gesture} tests the shortest horizon in common use for event vision. Our baselines consist of models built explicitly for extended temporal integration.

In conventional pipelines, the firing threshold is treated as a static hyperparameter tuned per task. We argue that the need for normalization and the extreme sensitivity of threshold selection reflect the same underlying limitation: normalization artificially stabilizes the pre-synaptic drive so that a rigid threshold remains viable. By closing the control loop directly around the threshold, this compensatory overhead becomes redundant.

To this end, we introduce HomeoLayer, a spiking formulation that governs network dynamics via adaptive threshold homeostasis rather than input standardization. Our core contributions are as follows:
\begin{itemize}[leftmargin=*]
    \item \textbf{Mechanism:} We propose a leaky integrate-and-fire (LIF)-based spiking layer governed by a homeostatic threshold controller, derived directly from closed-form spiking probabilities. Its pooling axis perfectly recovers the BatchNorm/LayerNorm dichotomy.
    \item \textbf{Cost efficiency:} At inference, HomeoLayer uses only addition and multiplication, stores no running statistics, and maintains a fixed, minimal footprint per neuron regardless of sequence length.
    \item \textbf{Performance parity:} Trained under standard field recipes, HomeoLayer matches per-timestep BatchNorm on SHD and exceeds it on SSC, all while holding a fraction of the per-neuron state.
    \item \textbf{Learned targets:} The firing-rate target is learned via exact gradients, successfully eliminating time-consuming manual threshold tuning.
    \item \textbf{Transferability:} The threshold controller reads spikes alone and transplants directly into state-of-the-art models like C-SiLIF and RadLIF, replacing their native normalization at a cost of roughly one accuracy point.
\end{itemize}

\section{Related work}
\label{sec:related}

\begin{table}[tb]
\centering
\footnotesize
\setlength{\tabcolsep}{2.5pt}
\renewcommand{\arraystretch}{1}
\begin{tabularx}{\columnwidth}{@{}>{}l X X l c c c@{}}
\toprule
\textbf{Method} & \textbf{Dynamic state} & \textbf{Update origin} & \textbf{Firing rate} & \textbf{No BPTT} & \textbf{Pool} & \textbf{Norm} \\
\midrule
\textbf{HomeoLayer (ours)} & Threshold $\theta$ & $\nabla(p_\text{s} - r^{*})^2$ & Controlled ($r^{*}$) & \aye & B/L & \aye \\
adLIF \citep{baronig2025adaptation} & Current $w$ & Task loss ($\nabla_{\!w}\mathcal{L}$) & Emergent & \nay & \nay & \nay \\
ALIF \citep{yin2021alif} & Threshold $\theta$ & Spike decay & Emergent & \nay & \nay & \nay \\
LSNN \citep{bellec2018lsnn} & Threshold $\theta$ & Spike decay & Emergent & \nay & \nay & \nay \\
SpiKL-IP \citep{zhang2019spiklip} & Gain/bias $f(I)$ & $\nabla \mathrm{KL}(p \,\|\, p_{\mathrm{tgt}})$ & Matched$^\dagger$ & \aye & \nay & \nay \\
Lateral Inh.\ \citep{liu2025lateral} & E/I connectivity & Architecture & Emergent & \nay & \nay & \aye \\
tdBN / BNTT / MPBN & Input drive & Moments & Uncontrolled & -- & Impl. & Base \\
SpikeInit \citep{shi2026spikeinit} & None (initialization) & -- & Set at initialization & -- & \nay & \nay \\
IS-SNN \citep{ma2026issnn} & Weights (static) & Analytic variance & Preserved by construction & -- & \nay & \nay \\
\bottomrule
\end{tabularx}
\caption{Comparison across rate-regulation and adaptive mechanisms. $^\dagger$SpiKL-IP adapts input transfer functions rather than thresholds.}
\label{tab:related}
\end{table}
\begin{figure}[tb]
\centerline{\includegraphics[width=0.9\linewidth]{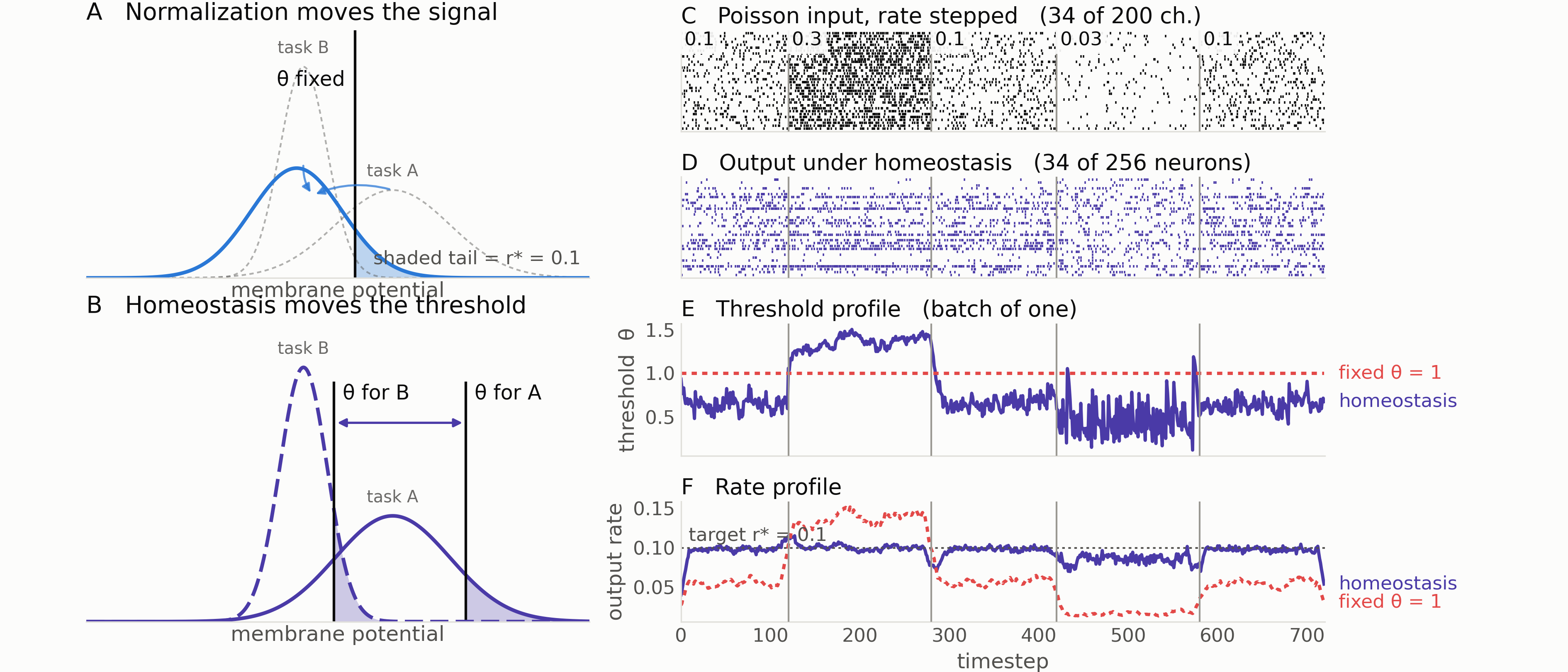}}
\caption{\textbf{Firing rate as the mass above threshold.}
\textbf{A} Normalization standardizes each distribution so the fixed $\theta$ cuts off firing rate $r^{*}$.
\textbf{B} Homeostasis moves $\theta$ to maintain $r^{*}$. \textbf{C--F} Measured on one weight-normalized LIF layer of $256$ neurons, batch of one,
input rate stepped $0.1\rightarrow0.3\rightarrow0.1\rightarrow0.03\rightarrow0.1$.}
\label{fig:principle}
\end{figure}

\textbf{Normalization in SNNs.} 
As SNNs deepened, standard normalization techniques \citep{ioffe2015batchnorm, ba2016layernorm} were repurposed into temporal variants. tdBN ties pre-synaptic variance directly to the firing threshold \citep{zheng2021tdbn}, BNTT assigns independent statistics to each timestep to track non-stationary dynamics \citep{kim2021bntt}, and MPBN standardizes membrane potential trajectories directly \citep{guo2023mpbn}. All share our core premise: normalization exists primarily so a static threshold remains functional (Figure~\ref{fig:principle}A). Instead, we adapt the threshold directly (Figure~\ref{fig:principle}B). Two recent works remove normalization from deep image SNNs entirely by construction. SpikeInit \citep{shi2026spikeinit} initializes the weights and surrogate width so that firing rates and gradient magnitudes are stable at the onset of training; IS-SNN \citep{ma2026issnn} standardizes weights analytically and scales residual branches so that firing rates do not decay with depth. Both approaches fix the threshold ($0.5$ and $1$), operate exclusively at $T=4$ to $16$ on static or frame-binned image benchmarks, and leave every layer parameter fixed post-training, meaning the operating point is set open-loop and must hold regardless of data dynamics. In contrast, HomeoLayer addresses long event streams where the drive is highly non-stationary within a sequence, requiring closed-loop adaptation: the threshold continuously adapts at inference toward a learned rate. The two approaches are complementary, as an initialization scheme like SpikeInit could seamlessly seed HomeoLayer's weights.

\textbf{Adaptation and related claims.} 
Dynamic thresholds entered deep SNNs through LSNN's spike-triggered exponential decay \citep{bellec2018lsnn}, a decay rate later made learnable by ALIF \citep{yin2021alif}. Alternatively, \citet{baronig2025adaptation} introduce learned subthreshold adaptation currents, asserting that explicit normalization is redundant in adaptive recurrent networks. Rather than testing this claim in isolation, Section~\ref{sec:transfer} benchmarks our transplanted threshold controller directly against the native normalization layers of two such models.

\textbf{Homeostasis and alternatives.} 
Homeostatic intrinsic plasticity typically tunes neuronal excitability toward target profiles via gradient descent \citep{triesch2005gradient} or KL-divergence minimization \citep{zhang2019spiklip}, while synaptic scaling adjusts weights directly \citep{turrigiano2004homeostatic}. Architecturally, \citet{liu2025lateral} remove normalization using balanced excitatory-inhibitory circuits, introducing structural overhead where our method requires only three scalars per layer. Conceptually, our controller extends this homeostatic tradition but differs fundamentally in its closed-form derivation and direct replacement of normalization.

\textbf{Threshold controller distinctions.} 
Table~\ref{tab:related} highlights three core differences. First, our rule uses an explicit setpoint: rather than letting rates emerge organically from the input drive, we step the threshold proportionally to rate errors to actively maintain a specific target. Second, it is \emph{analytically derived} via exact gradient descent on the squared rate error. Third, rate errors are pooled across a population axis: batch pooling yields one threshold per neuron, while feature pooling yields batch-independent, sample-specific thresholds. Consequently, HomeoLayer avoids backpropagating adaptation states through time (unlike LSNN, ALIF, and adLIF) and operates bidirectionally (Figure~\ref{fig:principle}E--F)—lowering thresholds to rescue quiescent neurons and scaling updates by gradient density to act only where the threshold possesses active leverage.

\section{Theory}\label{sec:theory}

We adopt a probabilistic view of SNNs. In the forward pass, spikes sampled
from probability density functions (PDFs) propagate to the output layer. In the backward pass,
backpropagation adjusts those PDFs so that the spikes sampled from them yield high
task accuracy. Applying the backward step to the weights recovers ordinary training without
surrogate gradients; applying it to the threshold yields homeostasis. The homeostatic rule
is therefore derived rather than designed. Two identities are used hereafter. The spiking probability $p_\text{s}$ equals the expected number of spikes since
\[
\mathbb{E}[n_\text{s}] = 1\cdot p_\text{s}+0\cdot(1-p_\text{s})=p_\text{s}\text{,}
\]
and the spike variance is
\begin{equation}\label{equ:var_spike}
  \text{Var}(s)=p_\text{s}(1-\mathbb{E}[n_\text{s}])^2+(1-p_\text{s})\mathbb{E}[n_\text{s}]^2=p_\text{s}(1-p_\text{s})\text{.}
\end{equation}

\subsection{Probabilistic LIF Neuron}

\textbf{Forward pass.} We adopt an LIF model for the probabilistic neuron. The forward pass is carried by actual spikes, together with the synaptic current ($I_\text{syn}$) and membrane potential ($u_\text{ac}$) as follows:
\begin{equation*}
I_\text{syn}[t] = \beta I_\text{syn}[t-1] + \dfrac{w}{\tau_\text{syn}}\cdot s_\text{in}[t]\text{,}\qquad \beta = e^{-\Delta t/\tau_\text{syn}}\text{,}\qquad s_\text{in}[t]=\delta(t-\hat{t}_i)\text{,}
\end{equation*}
where $\hat{t}_i$ denotes the timing of the $i$-th input spike. The actual potential $u_\text{ac}$ is given by
\begin{equation*}
u_\text{ac}[t] = \alpha u_\text{ac}[t-1] + I_\text{syn}[t]\text{,}\qquad \alpha = e^{-\Delta t/\tau_u}\text{,}
\end{equation*}
which is reset to $u_\text{rst}$ in the same timestep if $u_\text{ac}\geq\theta$.

\textbf{Backward pass.} The backward pass is carried by the PDFs of the membrane potential
before reset (\textit{pre-reset} potential) and after it (\textit{post-reset} potential). Both are distinct from the actual potential $u_\text{ac}$ used in the forward pass. The pre-reset potential follows a closed-form distribution,
\[
p_u=\dfrac{1}{\sqrt{2\pi}\sigma_u}\exp\left(-\dfrac{(u-\mu_u)^2}{2\sigma_u^{2}}\right)=\dfrac{1}{\sigma_u}\phi\left(\dfrac{u-\mu_u}{\sigma_u}\right)\text{,}
\]
where $\phi$ is the standard normal density, and $\mu_u$ and $\sigma_u$ are respectively the mean
and standard deviation of the pre-reset potential. Each neuron therefore defines, at every
timestep, a spiking probability in closed form:
\begin{equation}\label{equ:p_sp}
  p_\text{s} = P(u\geq\theta) = \frac{1}{2} \left[ 1 - \text{erf}\left( \dfrac{\theta - \mu_u}{\sigma_u\sqrt{2}} \right) \right]\text{.}
\end{equation}
Under the soft expected-reset approximation, the post-reset mean $m_u$ and variance $q_u$ at
timestep $t$ are approximated as
\[
m_u[t] = (1-p_\text{s}[t])\mu_u[t] + p_\text{s}[t]u_\text{rst}\text{,}\qquad q_u[t] = (1-p_\text{s}[t])\sigma_u^2[t] + p_\text{s}[t](1-p_\text{s}[t])(\mu_u[t]-u_\text{rst})^2\text{.}
\]
The pre-reset values at the following timestep are obtained from $m_u[t]$ and $q_u[t]$:
\[
\mu_u[t+1] = \alpha m_u[t] + I_\text{syn}[t+1]\text{,}\qquad \sigma_u^2[t+1] = \alpha^2q_u[t] +  \sigma^2_\xi[t]\text{,}
\]
where $\sigma^2_\xi[t]$ receives two contributions: noise propagated from the previous layer, and noise injected within the current one. To bound the first, \textbf{all feedforward weight matrices are $\ell_2$-normalized}. The variance $\sigma^2_u$ could be set directly by injecting white noise of variance $\sigma_\xi^2$, but doing so is costly. We therefore use a surrogate variance $\sigma^2_{\xi,\text{surr}}$, treated as a hyperparameter. Unless otherwise stated, every result in this paper uses $\sigma^2_{\xi,\text{surr}}=0.1$ with no injected noise, so $\sigma^2_u$ is built from the surrogate variance and the propagated $q_u$ alone.

\textbf{Gradient estimation.} Because the spiking probability $p_\text{s}$ in Eq.~\ref{equ:p_sp} is differentiable, this formulation dispenses with surrogate gradients altogether.
\begin{equation}\label{equ:grad_p_sp}
\dfrac{\partial p_\text{s}}{\partial\mu_u}[t] = \dfrac{1}{\sigma_u[t]}\phi\left(\dfrac{\mu_u[t]-\theta}{\sigma_u[t]}\right)\text{.}
\end{equation}
This expression resembles the Gaussian surrogate gradient, but differs from it in being centered on the mean of the pre-reset potential rather than on the actual potential $u_\text{ac}$.

\subsection{Homeostasis by Threshold Adaptation}
\label{sec:derivation}

Consider a layer of $N$ neurons evaluated over a batch of size $B$, each with spiking probability
$p_{\text{s}}[t,b,n]$. The firing rate $r[t,b,n]$ within a sliding window $T_\text{w}$ is
\begin{equation}\label{equ:frate}
r[t,b,n]=\dfrac{1}{T_\text{w}}\sum_{\tau=0}^{T_\text{w}}\mathbb{E}[n_{\text{s}}[t-\tau,b,n]]=\dfrac{1}{T_\text{w}}\sum_{\tau=0}^{T_\text{w}}p_{\text{s}}[t-\tau,b,n]\text{.}
\end{equation}
Homeostasis requires a choice of pooling axis $A\in\left\{\textsc{batch},\textsc{layer}\right\}$.
All units along that axis share a single threshold, so pooling over the layer yields one
threshold per sample and pooling over the batch one per neuron, giving
$\theta_\text{L}\in\mathbb{R}^B$ and $\theta_\text{B}\in\mathbb{R}^N$, respectively. The mean
firing rate over the pooling axis is
\[
\text{mean}_\text{L}(r[t,b,n])\triangleq \bar r_\text{L}[t]=\dfrac{1}{N}\sum_{n=1}^Nr[t,b,n]\text{,}\qquad \text{mean}_\text{B}(r[t,b,n])\triangleq\bar r_\text{B}[t]=\dfrac{1}{B}\sum_{b=1}^Br[t,b,n]\text{.}
\]
We update the threshold $\theta_A$ online to drive $\bar r_A$ toward a target rate
$\bar r_A^*$, by gradient descent on the objective $\mathcal{L}_\text{rate}=0.5(\bar r_A - \bar r_A^*)^2$. The update requires the gradient $\partial\bar r/\partial\theta$, which follows from Eq.~\ref{equ:frate} as
\[
\dfrac{\partial\bar r_A}{\partial\theta_A}[t]=\dfrac{1}{T_\text{w}}\sum_{\tau=0}^{T_\text{w}}\text{mean}_A\left(\dfrac{\partial p_{\text{s}}}{\partial\theta_A}[t-\tau,b,n]\right)\text{.}
\]
Gradient descent on $\mathcal{L}_\text{rate}$ gives $\Delta\theta_A=-\eta_\theta(\bar r_A-\bar r_A^*)\,\partial\bar r_A/\partial\theta_A$. Writing $\varphi\triangleq-\partial p_\text{s}/\partial\theta=\sigma_u^{-1}\phi\big((\mu_u-\theta)/\sigma_u\big)>0$ for the density at threshold, the threshold update therefore becomes
\begin{equation}\label{equ:thres_update2}
\Delta\theta_A[t] = \eta_\theta\,(\bar r_A[t]-\bar r_A^*)\;\bar\varphi_A[t]\text{,}\qquad \bar\varphi_A[t]\triangleq\dfrac{1}{T_\text{w}}\sum_{\tau=0}^{T_\text{w}}\text{mean}_A\left(\varphi[t-\tau,b,n]\right)\text{,}
\end{equation}
so a rate above the target explicitly raises the threshold, and a rate below it explicitly lowers the threshold.
Unlike previous homeostatic schemes, this rule controls the firing rate directly against an explicit target $\bar r^*$. The threshold is uniquely re-initialized at the start of every run for both training and inference. Unlike BatchNorm, which carries static running statistics into inference, our controller re-derives its operating point directly from the input sequence, rendering it fundamentally batch-independent.

\section{HomeoLayer}
\label{sec:homeolayer}

While the theory in Section~\ref{sec:theory} is exact, evaluating transcendental functions (e.g., error functions) is prohibitively expensive on neuromorphic hardware. This section describes HomeoLayer: a practical module that implements the theory by estimating analytic terms directly from binary spikes for inference.

\subsection{Layer Structure}
\label{sec:module}

HomeoLayer processes input spikes through four sequential stages (Algorithm~\ref{alg:probleaky}):
\begin{enumerate}[leftmargin=*]
    \item \textbf{Low-pass synaptic filter.}
    \item \textbf{$\boldsymbol{\ell_2}$ weight normalization:} Every input weight vector is constrained to unit $\ell_2$ norm. This rigorously bounds the variance propagated from preceding layers, safely allowing $\sigma_u$ to be treated as a constant surrogate variance.
    \item \textbf{Per-feature affine:} We apply a learned scale and shift ($x \leftarrow \gamma x + b$) immediately prior to LIF integration. This offsets the rigidity of the $\ell_2$ norm and restores the expressive scaling standard normalization provides, adding only $2N$ parameters per layer without running statistics.
    \item \textbf{Threshold controller:} Governed by Eq.~\ref{equ:thres_update2}, it dynamically adjusts the LIF threshold using strictly spike-based estimators.
\end{enumerate}

\subsection{Spike-Only Estimators and Target Learning}
\label{sec:estimators}

To bypass expensive evaluations of $p_\text{s}$ at inference, we approximate the spiking probability as a sigmoid:
$p_\text{s} \approx \sigma(k(\mu_u - \theta))$ with $k=1.702/\sigma_u$.
Consequently, the threshold gradient reduces to $\partial p_\text{s}/\partial\theta \approx -k\,\text{Var}(s)$, where spike variance $\text{Var}(s)$ is given by Eq.~\ref{equ:var_spike}.

An unbiased estimator for a neuron's spike variance $\text{Var}(s)$ is simply the expected one-bit flip between consecutive timesteps (i.e., $s[t] \neq s[t+1]$). By replacing the analytic terms in Eq.~\ref{equ:thres_update2} with empirical spike counts (for the rate error) and one-bit flip statistics (for the gradient density $\bar\varphi$), the threshold update executes using only addition and multiplication:
\[
\Delta\theta_A[t] = \eta_\theta\underbrace{(\bar r_A[t]-\bar r_A^*)}_{\text{Empirical Spike Count Error}}\times\underbrace{\textstyle\frac{1}{T_\text{w}}\sum_{\tau=0}^{T_\text{w}}\text{mean}_A\left(\text{Var}(s[t-\tau]\right)}_{\text{1-Bit Flip Statistic } (\bar\varphi)}.
\]
A gain floor $\varphi_{\min}$ may be applied to prevent a permanently silent layer from entering an absorbing state in which its updates stall. No HomeoLayer experiment in this paper utilizes this floor ($\varphi_{\min}=0$, Table~\ref{tab:hparams}). It is only active in the transplanted controller detailed in Appendix~\ref{app:transfer}. The controller operation is fully detailed in Algorithm~\ref{alg:controller}.

\textbf{Ablation note:} While the spike-flip estimator efficiently guides the threshold controller, substituting it for the exact analytic weight gradient degrades accuracy by several points on feedforward architectures. Therefore, HomeoLayer strictly uses the exact closed-form gradient (Eq.~\ref{equ:grad_p_sp}) for weight updates during training, isolating the spike-only estimator to the threshold controller at inference.

\textbf{Learning the target.} The target rate is parameterized as $r^{*}=\sigma(\rho)$ via one trained logit $\rho$ per layer, and learned end-to-end through the exact gradient $\partial p_\text{s}/\partial\theta$ at the cost of only one scalar per layer; no artificial target floor is applied to HomeoLayer (though the transplanted controller in Appendix~\ref{app:transfer} utilizes one). Under both pooling axes, a layer's target is explicitly shared by its neurons and samples. However, each layer retains its own independent target, and these learned targets naturally diverge between layers by over an order of magnitude depending on network depth (Appendix~\ref{app:targets}).

\subsection{Layer Homeostasis as a Normalization}
\label{sec:softmax}

Under \textsc{layer} pooling, a single threshold $\theta_\text{L}[b]$ is shared by all $N$ neurons for a sample, and the threshold controller drives it until $\bar r_\text{L}=r^{*}$. The spiking probability approximation to a sigmoid writes every neuron's spiking probability as the same link (sigmoid) applied to its own drive, offset by a shared scalar (threshold): $p_{\text{s},n}=\sigma(k(\mu_{u,n}-\theta_\text{L}))$ with $k=1.702/\sigma_u>0$. We write the pooled rate $F$ and the pooled gain $\bar\varphi$ of Eq.~\ref{equ:thres_update2} under this approximation as functions of the shared threshold:
\[
F(\theta)=\textstyle\frac{1}{N}\sum_{n=1}^{N}\sigma\!\big(k(\mu_{u,n}-\theta)\big)\text{,}\qquad
\bar\varphi(\theta)=\frac{1}{N}\textstyle\sum_{n=1}^{N}k\,\sigma'\!\big(k(\mu_{u,n}-\theta)\big)\text{,}
\]
so that, within a window over which the drive is stationary, the layer-pooled update reads $\theta\leftarrow\theta+\eta_\theta\,(F(\theta)-r^{*})\,\bar\varphi(\theta)$.

\begin{proposition}[The layer-pooled fixed point is a normalizer]
\label{prop:fixedpoint}
Let $N\geq1$, $k>0$, $\boldsymbol{\mu}_u\in\mathbb{R}^{N}$ and $r^{*}\in(0,1)$. Then:
(i) there exists a unique $\theta^{*}\in\mathbb{R}$ with $F(\theta^{*})=r^{*}$, equivalently
$\sum_{n}p_{\text{s},n}(\theta^{*})=Nr^{*}$;
(ii) $\theta^{*}$ is the unique fixed point; and
(iii) $\theta^{*}$ is locally asymptotically stable if $0<\eta_\theta\,\bar\varphi(\theta^{*})^{2}<2$.
\end{proposition}

The fixed-point equation of (i) is fundamentally a normalization: scores $\mu_{u,n}$ are passed through a fixed link and one shared offset is chosen so that the total mass is a prescribed constant. The threshold $\theta_\text{L}$ is therefore not a nuisance parameter but the normalizer itself, and the threshold controller acts as a convergent fixed-point solver. 

Across the $N$ neurons in a layer, their mean pre-reset potentials $\mu_{u,n}$ differ. We write their standard deviation over the neurons as $\mathrm{sd}(\mu_u)$. The spiking probability of neuron $n$ is a sigmoid function of $k(\mu_{u,n}-\theta_\text{L})$, and $k^{-1}(=\sigma_u/1.702)$ represents the width of that sigmoid curve. The layer's behavior is determined by the ratio of the potential spread to this curve width:
\[
D\;\triangleq\;k\,\mathrm{sd}(\mu_u)\;=\;1.702\,\mathrm{sd}(\mu_u)/\sigma_u\text{.}
\]

\textbf{Small $\boldsymbol{D}$ cases.} Here, most neurons stay in the graded region of the curve. At a low firing rate target $\bar r^*$, every neuron's spiking probability is small, and thus close to an exponential, $\sigma(x)\approx e^{x}$. The mass constraint of (i) in Proposition~\ref{prop:fixedpoint} leads to $e^{-k\theta_\text{L}}\sum_n e^{k\mu_{u,n}}=Nr^{*}$, and solving for the threshold yields:
\[
p_{\text{s},n} \;\approx\; Nr^{*}\,\mathrm{softmax}(k\boldsymbol{\mu}_u)_n\text{,}\qquad
\theta_\text{L} \;\approx\; \dfrac{1}{k}\left[\log\textstyle\sum_{n=1}^Ne^{k\mu_{u,n}} - \log Nr^{*}\right]\text{.}
\]
Each neuron's spiking probability effectively becomes a softmax over the mean pre-reset potentials, scaled to the prescribed mass.

\textbf{Large $\boldsymbol{D}$ cases.} The neurons' mean pre-reset potentials are spread far wider than the sigmoid curve, causing a number of neurons to stay either well above or well below the threshold. The sigmoid therefore acts as a step function: $p_{\text{s},n}\rightarrow\mathbf{1}[\mu_{u,n}>\theta_\text{L}]$. The same mass constraint then keeps the $Nr^{*}$ most strongly driven neurons active. This is equivalent to a winner-take-all (WTA) mechanism in which the number of winners is set by the rate target $\bar r^*$. These dynamics are analyzed empirically in Appendix~\ref{app:softmax}.

Softmax and $k$-winner-take-all are thus the two ends of a single continuous mechanism, dynamically selected by the pre-reset potential distribution. This \textsc{layer} pooling highlights the normalizer within each sample quantity, demonstrating why a batch of one is not a special case. \textsc{Batch} pooling lacks a shared offset to normalize against; thus, the pooling axis inherently dictates whether the layer computes competitive normalization across neurons or merely regulates them individually.

\section{Experiments}
\label{sec:experiments}

\subsection{Protocol}\label{sec:protocol}

Because our core claim is one of substitution, controlled relative differences matter more than absolute benchmark scores. Every comparison isolates the normalization mechanism by holding all other conditions (architecture, parameter budget, optimizer) strictly constant. \textbf{Unless otherwise stated, ``HomeoLayer'' denotes the layer-pooled variant.} While a more advanced architecture would likely elevate absolute accuracy across all methods, our evaluation focuses strictly on the normalization differential.
We evaluate on long event streams (SHD, SSC, GSC, N-MNIST) using two SNN architectures (detailed in Appendix~\ref{app:arch}). All models are trained under single-step truncation rather than BPTT, using the hyperparameters in Table~\ref{tab:hparams}. Accuracy is reported across three seeds ($n=3$).

\textbf{Feedforward SNN (FFSNN):} A baseline architecture comprising an input linear layer, one hidden linear layer, and a readout layer.

\textbf{Attention SNN (AttnSNN):} An architecture featuring an input layer, two linear attention layers---whose fast weights are updated via the delta rule \citep{widrow1960adaptive,schlag2021linear}---and a readout layer.

\textbf{Baselines.} We benchmark HomeoLayer against fixed threshold cases, standard BNTT (per-timestep BatchNorm), and LayerNorm. These baselines are trained using identical hyperparameters but rely on conventional boxcar surrogate gradients (Table~\ref{tab:hparams}). Note that tdBN (which shares a single set of batch statistics across all timesteps) failed to yield comparable accuracy in our setup and is therefore excluded from the main comparisons.

\subsection{HomeoLayer replaces normalization}
\label{sec:replacement}

\begin{table}[tb]
\caption{HomeoLayer against fixed $\theta\in\{0.25, 0.5, 1\}$, BNTT, and LayerNorm.}
\label{tab:main}
\centering
\resizebox{0.9\columnwidth}{!}{%
\begin{tabular}{ccccccc}
\toprule
\textbf{Dataset} & \textbf{Model} & \textbf{Fixed $\theta$ (best of 3)} & \textbf{BNTT} & \textbf{LayerNorm} & \textbf{HomeoLayer} & $\mathbf{\Delta}$ \\
\midrule
SHD    & AttnSNN   & 93.71$\pm$0.88 & 93.61$\pm$0.43 & 93.08$\pm$0.67 & 93.95$\pm$0.38 & +0.24 \\
SSC    & AttnSNN   & 71.05$\pm$0.37 & 71.60$\pm$0.23 & 69.07$\pm$0.69 & 74.52$\pm$0.42 & +2.92 \\
GSC    & AttnSNN   & 82.87$\pm$0.35 & 86.67$\pm$0.23 & 84.74$\pm$0.33 & 86.88$\pm$0.09 & +0.21 \\
SHD    & FFSNN     & 90.18$\pm$0.87 & 92.52$\pm$0.42 & 84.11$\pm$0.51 & 90.39$\pm$0.34 & -2.13 \\
NMNIST & FFSNN     & 98.63$\pm$0.03 & 98.66$\pm$0.02 & 98.66$\pm$0.01 & 98.77$\pm$0.09 & +0.11 \\
\bottomrule
\end{tabular}%
}
\end{table}

Table~\ref{tab:main} presents the central result of this paper. Evaluated against the best baseline (each trained under its own distinct recipe), HomeoLayer achieves parity on three of the five benchmarks and outperforms on one. Specifically, it performs within $0.24$, $0.21$, and $0.11$ points on SHD AttnSNN, N-MNIST FFSNN, and GSC AttnSNN. On SSC, HomeoLayer significantly outperforms BNTT by $2.92$ points (seven standard deviations). The sole exception is SHD FFSNN, where BNTT retains a $2.13$-point lead. 

The fixed-threshold column isolates the hyperparameter that the threshold controller actively eliminates. Its optimal value is architecture-dependent (Appendix~\ref{app:sensitivity}) and can only be discovered via an exhaustive sweep. 
On highly sensitive tasks (like SSC and GSC), accuracy degrades monotonically with sub-optimal thresholds. Even at its best swept value, the fixed threshold significantly trails HomeoLayer by $3.5$ points on SSC AttnSNN and $4.0$ points on GSC. Ultimately, a fixed threshold only competes with the threshold controller when perfectly manually tuned. The threshold controller discovers this optimal operating point autonomously via learned feedback.

We delimit our claims explicitly. On SHD AttnSNN, GSC, and N-MNIST, the performance gaps fall within a single seed standard deviation or a fraction of a point, demonstrating exact comparability rather than absolute superiority. The central claim we advance is that HomeoLayer strictly matches the performance of heavy temporal normalization across distinct architectures and modalities, achieving this parity at a fraction of the per-timestep state. Appendix~\ref{app:sens} comprehensively varies the hyperparameters that HomeoLayer introduces (surrogate variance, controller gain, initial threshold, window, and target initialization) sequentially on SHD, and Appendix~\ref{app:gesture} successfully applies the layer to a published convolutional network on DVS-Gesture evaluated at a tight $T{=}16$ horizon.

\textbf{Replacement of iterative threshold searches.} 
HomeoLayer with learning the firing rate target allows us to avoid time-consuming iterative searches for optimal threshold. In Table~\ref{tab:main}, the hand-set threshold results in good accuracy because 
preliminary experiments found an appropriate threshold value. Learning in SNNs is significantly sensitive to the threshold as shown in Table~\ref{tab:sensitivity} in Appendix~\ref{app:sensitivity}, where the full accuracy values for $\theta\in\left\{0.25,0.5,1\right\}$ are reported. Therefore, we can largely accelerate SNN learning by using HomeoLayer with learning the firing rate target. 
The cost of firing rate target learning is marginal since it can reuse the existing backprop pipeline.

\subsection{Implementation cost}
\label{sec:cost}

\begin{table}[t]
\centering
\caption{Number of variables per neuron for inference. The numbers of timesteps and neurons in the same layer are denoted by $T$ and $N$, respectively. BNTT is evaluated in its folded form (where frozen statistics are mathematically absorbed into a per-timestep scale and shift); unfolded, it evaluates a computationally expensive square root and a division at every single step.}
\label{tab:cost}
\resizebox{0.85\columnwidth}{!}{%
\begin{tabular}{lccccc}
\toprule
\textbf{Method} & \textbf{Affine} & \textbf{Statistics} & \textbf{Controller} & \textbf{Total} & $\sqrt{\cdot}$, $\div$ \\
\midrule
BNTT                       & $2T$ & $2T$  & --                 & $4T$          & \nay \\
LayerNorm                  & $2$  & $2/N$ & --                 & $2 + 2/N$     & \aye \\
\textbf{HomeoLayer, \textsc{batch}} & $2$  & --   & $2T_\text{w}+1+3/N$ & $2T_\text{w}+3+3/N$ & \nay \\
\textbf{HomeoLayer, \textsc{layer}} & $2$  & --   & $(2T_\text{w}+4)/N$ & $2+(2T_\text{w}+4)/N$ & \nay \\
\bottomrule
\end{tabular}%
}
\end{table}

Table~\ref{tab:cost} compares the per-neuron inference memory footprint of each normalization mechanism. BNTT maintains a distinct mean and variance for every neuron at every timestep ($2T$ values) alongside a per-timestep affine transform, totaling $4T$ variables per neuron; Table~\ref{tab:cost} accounts for this in its theoretically optimal folded form, wherein frozen statistics are mathematically absorbed into a scale and shift per timestep, successfully eliminating inference-time square root or division operations. LayerNorm requires two affine variables per neuron and computes shared layer statistics dynamically, mandating the evaluation of a square root and a division at every timestep.

Folded time-invariant BatchNorm's inference cost resolves to a simple per-neuron multiply--add. This exactly matches HomeoLayer's affine cost. However, the HomeoLayer controller additionally requires two spike counts over the layer, one scalar update, and one broadcast per layer and timestep (Appendix~\ref{app:ops} provides exact operational counts). Therefore, HomeoLayer's inference computational cost is not strictly lower than folded time-invariant BatchNorm's. The actual cost that HomeoLayer eliminates in this specific comparison is the manual threshold hyperparameter search and the heavy batch-dependent statistics required during training. When evaluated against dynamic BNTT, HomeoLayer decisively removes the massive per-timestep state; against LayerNorm, it removes the computationally expensive square root and division at every timestep.

HomeoLayer similarly allocates two variables per neuron for its affine transform but holds zero statistical state; its sole remaining state is governed by the controller. Under \textsc{batch} pooling (Algorithm~\ref{alg:controller}), the threshold controller tracks two ring buffers of length $T_\text{w}$ and a current threshold ($2T_\text{w}+1$ variables per neuron), plus three layer-shared scalars (learning rate $\eta_\theta$, target firing rate $\bar r^*$, and initial threshold). Under \textsc{layer} pooling (Algorithm~\ref{alg:controller}), this entire controller state is shared globally across the layer, reducing the controller's footprint to just $(2T_\text{w}+4)/N$ variables per neuron. Because we set $T_\text{w}=1$ throughout this work, this memory overhead is strictly marginal. 

Crucially, both HomeoLayer variants rely exclusively on addition and multiplication at test time and within the controller during training. By entirely eliminating square root and division evaluations at every stage and maintaining zero per-timestep state, HomeoLayer provides a highly hardware-compatible regulatory mechanism for neuromorphic substrates.

\subsection{Ablation Study}\label{sec:ablation}

\begin{wraptable}[8]{r}{0.55\columnwidth}
\centering
\vspace{-12pt}
\caption{Spike-flip statistic vs.\ closed-form gradient.}
\label{tab:ablation}
\resizebox{0.53\columnwidth}{!}{%
\begin{tabular}{cccc}
\toprule
\textbf{Dataset} & \textbf{Model} & \textbf{Approx grad} & \textbf{Closed-form grad} \\
\midrule
SHD    & AttnSNN & 93.98$\pm$0.76 & 93.95$\pm$0.38 \\
SSC    & AttnSNN & 68.55$\pm$0.64 & 74.52$\pm$0.42 \\
GSC    & AttnSNN & 85.79$\pm$0.26 & 86.88$\pm$0.09 \\
SHD    & FFSNN   & 86.74$\pm$0.33 & 90.39$\pm$0.34 \\
NMNIST & FFSNN   & 98.23$\pm$0.08 & 98.77$\pm$0.09 \\
\bottomrule
\end{tabular}%
}
\end{wraptable}

\textbf{Spike-flip statistics as the weight gradient.} The threshold controller seamlessly reads the spike-flip statistics (unbiased estimator) as its gain $\hat\varphi$ (Section~\ref{sec:estimators}). A natural ablation asks whether these same binary statistics can entirely replace the closed-form weight gradient, allowing the entire layer to train using only simple spike statistics. 

\begin{wraptable}[8]{r}{0.55\columnwidth}
\centering
\vspace{-10pt}
\caption{Batch pooling vs. layer pooling.}
\label{tab:pooling}
\resizebox{0.53\columnwidth}{!}{%
\begin{tabular}{lccc}
\toprule
\textbf{Dataset} & \textbf{Model} & \textbf{Accuracy (batch)} & \textbf{Accuracy (layer)} \\
\midrule
SHD & AttnSNN & 93.27$\pm$0.24 & \textbf{93.95$\pm$0.38}\\
SSC & AttnSNN & 70.80$\pm$0.08 & \textbf{74.52$\pm$0.42}\\
GSC & AttnSNN & 84.35$\pm$0.19 & \textbf{86.88$\pm$0.09}\\
SHD & FFSNN & \textbf{91.58$\pm$0.39} & 90.39$\pm$0.34\\
NMNIST & FFSNN & 98.51$\pm$0.03 & \textbf{98.77$\pm$0.09}\\
\bottomrule
\end{tabular}%
}
\end{wraptable}

Table~\ref{tab:ablation} reports the outcome for all architectures when trained exclusively with the unbiased estimator. The results are notably split: AttnSNN on SHD and GSC successfully reaches the closed-form counterpart's accuracy, while the remaining configurations fall several percentage points short. Given this inconsistency across models and datasets, the exact closed-form gradient retains its role as HomeoLayer's default for weight updates, confining the lightweight unbiased estimator strictly to the threshold controller at inference.

\textbf{Pooling axis.} Layer pooling outperforms its \textsc{batch} counterpart across the three attention benchmarks and N-MNIST, with the SHD feedforward architecture being the sole exception (Table~\ref{tab:pooling}). We adopt layer pooling as our canonical default for the following reasons:\\
\textbf{Batch independence:} A layer-pooled threshold is derived strictly within-sample, ensuring that predictions remain entirely independent of batch composition. Consequently, inference at a batch size of one (online processing) is naturally supported, whereas batch pooling intrinsically couples samples and degenerates in the single-sample limit.\\
\textbf{No accuracy penalty:} As detailed in Table~\ref{tab:pooling}, layer pooling successfully pulls ahead on four of the five evaluation rows and only falls behind by $1.2$ points for FFSNN on SHD.\\
\textbf{Low-cost controller:} Because layer pooling requires only a single threshold per sample per layer, the controller's memory footprint per neuron asymptotically vanishes as $\mathcal{O}(1/N)$ (Table~\ref{tab:cost}). Conversely, batch pooling mandates maintaining a distinct threshold state for every neuron.

\subsection{Threshold controller transplants into different models}
\label{sec:transfer}

HomeoLayer is built on LIF, but its threshold controller reads spikes only, so it can
be transplanted into different neuron models. We port it, together with the $\ell_2$
weight normalization, into C-SiLIF~\citep{fabre2025silif} and
RadLIF~\citep{bittar2022radlif}, which are adaptive neuron models that achieve the state-of-the art on SHD and SSC. We replaced only normalization with our threshold controller and trained them under the reported configurations and backprop pipeline. The results are listed in Table~\ref{tab:transfer} in Appendix~\ref{app:transfer}. In C-SiLIF and RadLIF, our threshold controller replaces the native normalization at the cost of $1.1\%-1.4\%$ accuracy loss. These models regulate their own potential distribution relative to threshold through learned per-neuron dynamics, which the shared firing rate target competes with. 
Appendix~\ref{app:transfer} gives the evaluation protocol.

\section{Limitations}
\label{sec:limitations}

While HomeoLayer achieves competitive parity with conventional normalization, its absolute accuracies fall slightly below the published state-of-the-art on SHD, SSC, and GSC given the use of plain architectures. The primary contribution of this work lies in the mechanism and its hardware efficiency rather than securing top benchmark positions. Furthermore, our evidence is weighted toward audio datasets. Visual event tasks are thoroughly covered by N-MNIST and by a convolutional network evaluating DVS-Gesture in Appendix~\ref{app:gesture}; however, expansive visual benchmarks like N-ImageNet remain untested.

Transplanting the threshold controller into adaptive models incurs a minor accuracy penalty of $1.1$ to $1.4$ points \citep{bittar2022radlif,fabre2025silif}. Because these adaptive neurons self-regulate through learned per-neuron dynamics, enforcing a shared rate target competes directly with their learned heterogeneity. Consequently, HomeoLayer may be best deployed as a normalization replacement in architectures fundamentally constructed around a fixed threshold, rather than as a universal upgrade for all SNNs.

\section{Conclusion}
\label{sec:conclusion}

Standard normalization artificially standardizes incoming signals to ensure a fixed threshold remains usable. HomeoLayer flips this paradigm: it dynamically adjusts the threshold to accommodate whatever signal arrives, accomplishing this using only basic addition and multiplication operations. Across two distinct architectures and multiple long-event modalities, this homeostatic approach proves competitive with per-timestep batch normalization. It eliminates the persistent per-timestep statistics required by temporal normalization, fundamentally removes the batch-coupling dependence inherent in training, fully sidesteps the computationally expensive square roots and divisions that per-sample normalization mandates at every timestep, and completely eliminates the threshold as a rigid hyperparameter. Although tailored for LIF neurons, the threshold controller is inherently portable, successfully replacing normalization in published adaptive-neuron models with minimal performance trade-offs. Ultimately, this work demonstrates that closed-loop threshold adaptation is a highly effective, hardware-native alternative to normalization in SNNs.

\subsection*{AI use statement}

In this work, we used generative AI tools for providing feedback on research experiments.
We have not used generative AI tools for other tasks with required disclosure,
and the rest of the required disclosure tasks are not applicable to this work.
Additionally, we used generative AI tools for creating images, editing software code, editing a research paper to improve readability, and title proposal. We have reviewed all AI-assisted work. LLM-generated code was verified and tested for correctness. We take responsibility for the final content of this work,
including text, claims or artifacts produced with the aid of generative AI.

\subsection*{Reproducibility Statement}

To ensure full reproducibility, HomeoLayer is completely specified in Section~\ref{sec:module} and provided as pseudocode in Appendix~\ref{app:pseudocode} (Algorithms~\ref{alg:probleaky} and~\ref{alg:controller}, which include the target-learning step). 

The two evaluated architectures, their dataset-specific dimensions, and the attention mechanism equations are detailed in Appendix~\ref{app:arch} (Table~\ref{tab:dims}). Every hyperparameter for both our model and all baselines is explicitly listed in Table~\ref{tab:hparams} (Appendix~\ref{app:arch}). Notably, no hyperparameters were tuned on a per-dataset basis. The experimental protocol---including the single-step truncation scheme, data processing logic (time/channel binning and GSC log-mel standardization), and the three-seed evaluation convention---is fully described in Section~\ref{sec:protocol} and Appendix~\ref{app:arch}. 

Comprehensive supporting data are fully tabulated across the appendices: this includes the per-threshold accuracies underlying the fixed-threshold baseline (Appendix~\ref{app:sensitivity}), the sensitivity analysis covering the controller's own hyperparameters (Appendix~\ref{app:sens}), the successful convolutional DVS-Gesture experiment (Appendix~\ref{app:gesture}), the preliminary backpropagation-free result (Appendix~\ref{app:local}), the detailed controller operation count (Appendix~\ref{app:ops}), and the layer-specific learned rate targets (Appendix~\ref{app:targets}). The fixed-point derivation presented in Section~\ref{sec:softmax} is formally proved in Appendix~\ref{app:proof}. Finally, the adaptive-model transplant experiments are detailed in Appendix~\ref{app:transfer}.

Complete source code for HomeoLayer, both architectures, all baselines, the trained model analysis, and the transplant patches for published models---alongside deterministic execution commands for every reported run---is available anonymously at \url{https://github.com/dooseokjeong/snn_homeolayer}.

\section*{Acknowledgments}
This research was supported by Institute of Information \& communications Technology Planning \& Evaluation (IITP) grants funded by the Korea government (MSIT) (RS-2023-00229689, RS-2023-00253914, RS-2025-02218733).

\bibliographystyle{iclr2027_conference}
\bibliography{iclr2027_conference}

@inproceedings{ioffe2015batchnorm,
  title     = {Batch normalization: Accelerating deep network training by reducing internal
               covariate shift},
  author    = {Ioffe, Sergey and Szegedy, Christian},
  booktitle = {International Conference on Machine Learning (ICML)},
  year      = {2015}
}

@article{ba2016layernorm,
  title   = {Layer normalization},
  author  = {Ba, Jimmy Lei and Kiros, Jamie Ryan and Hinton, Geoffrey E.},
  journal = {arXiv preprint arXiv:1607.06450},
  year    = {2016}
}

@inproceedings{zheng2021tdbn,
  title     = {Going deeper with directly-trained larger spiking neural networks},
  author    = {Zheng, Hanle and Wu, Yujie and Deng, Lei and Hu, Yifan and Li, Guoqi},
  booktitle = {AAAI Conference on Artificial Intelligence},
  year      = {2021}
}

@article{kim2021bntt,
  title   = {Revisiting batch normalization for training low-latency deep spiking neural
             networks from scratch},
  author  = {Kim, Youngeun and Panda, Priyadarshini},
  journal = {Frontiers in Neuroscience},
  volume  = {15},
  pages   = {773954},
  year    = {2021}
}

@inproceedings{guo2023mpbn,
  title     = {Membrane potential batch normalization for spiking neural networks},
  author    = {Guo, Yufei and Zhang, Yuhan and Chen, Yuanpei and Peng, Weihang and Liu, Xiaode
               and Zhang, Liwen and Huang, Xuhui and Ma, Zhe},
  booktitle = {IEEE/CVF International Conference on Computer Vision (ICCV)},
  year      = {2023}
}

@inproceedings{bellec2018lsnn,
  title     = {Long short-term memory and learning-to-learn in networks of spiking neurons},
  author    = {Bellec, Guillaume and Salaj, Darjan and Subramoney, Anand and Legenstein, Robert
               and Maass, Wolfgang},
  booktitle = {Advances in Neural Information Processing Systems (NeurIPS)},
  year      = {2018}
}

@article{yin2021alif,
  title   = {Accurate and efficient time-domain classification with adaptive spiking recurrent
             neural networks},
  author  = {Yin, Bojian and Corradi, Federico and Boht{\'e}, Sander M.},
  journal = {Nature Machine Intelligence},
  volume  = {3},
  number  = {10},
  pages   = {905--913},
  year    = {2021}
}

@article{baronig2025adaptation,
  title   = {Advancing spatio-temporal processing in spiking neural networks through adaptation},
  author  = {Baronig, Maximilian and Ferrand, Romain and Sabathiel, Silvester and
             Legenstein, Robert},
  journal = {Nature Communications},
  year    = {2025},
  note    = {arXiv:2408.07517}
}

@inproceedings{triesch2005gradient,
  title     = {A gradient rule for the plasticity of a neuron's intrinsic excitability},
  author    = {Triesch, Jochen},
  booktitle = {International Conference on Artificial Neural Networks (ICANN)},
  year      = {2005}
}

@article{turrigiano2004homeostatic,
  title   = {Homeostatic plasticity in the developing nervous system},
  author  = {Turrigiano, Gina G. and Nelson, Sacha B.},
  journal = {Nature Reviews Neuroscience},
  volume  = {5},
  number  = {2},
  pages   = {97--107},
  year    = {2004}
}

@article{zhang2019spiklip,
  title   = {Information-theoretic intrinsic plasticity for online unsupervised learning in
             spiking neural networks},
  author  = {Zhang, Wenrui and Li, Peng},
  journal = {Frontiers in Neuroscience},
  volume  = {13},
  pages   = {31},
  year    = {2019}
}

@article{liu2025lateral,
  title   = {Training deep normalization-free spiking neural networks with lateral inhibition},
  author  = {Liu, Peiyu and Ding, Jianhao and Yu, Zhaofei},
  journal = {arXiv preprint arXiv:2509.23253},
  year    = {2025}
}

@article{davies2018loihi,
  title     = {Loihi: A neuromorphic manycore processor with on-chip learning},
  author    = {Davies, Mike and Srinivasa, Narayan and Lin, Tsung-Han and Chinya, Gautham and Cao, Yongqiang and Choday, Sri Harsha and Dimou, Georgios and Joshi, Prasad and Imam, Nabil and Jain, Shweta and Liao, Yuyun and Lin, Chit-Kwan and Lines, Andrew and Liu, Ruokun and Mathaikutty, Deepak and McCoy, Steven and Paul, Arnab and Tse, Jonathan and Venkataramanan, Guruguhanathan and Weng, Yi-Hsin and Wild, Andreas and Yang, Yoonseok and Wang, Hong},
  journal   = {IEEE Micro},
  volume    = {38},
  number    = {1},
  pages     = {82--99},
  year      = {2018}
}

@inproceedings{orchard2021loihi2,
  title     = {Efficient neuromorphic signal processing with {Loihi} 2},
  author    = {Orchard, Garrick and Frady, E. Paxon and Rubin, Daniel Ben Dayan and Sanborn, Sophia and Shrestha, Sumit Bam and Sommer, Friedrich T. and Davies, Mike},
  booktitle = {IEEE Workshop on Signal Processing Systems (SiPS)},
  pages     = {254--259},
  year      = {2021}
}

@article{merolla2014truenorth,
  title     = {A million spiking-neuron integrated circuit with a scalable communication network and interface},
  author    = {Merolla, Paul A. and Arthur, John V. and Alvarez-Icaza, Rodrigo and Cassidy, Andrew S. and Sawada, Jun and Akopyan, Filipp and Jackson, Bryan L. and Imam, Nabil and Guo, Chen and Nakamura, Yutaka and Brezzo, Bernard and Vo, Ivan and Esser, Steven K. and Appuswamy, Rathinakumar and Taba, Brian and Amir, Arnon and Flickner, Myron D. and Risk, William P. and Manohar, Rajit and Modha, Dharmendra S.},
  journal   = {Science},
  volume    = {345},
  number    = {6197},
  pages     = {668--673},
  year      = {2014}
}

@article{furber2014spinnaker,
  title     = {The {SpiNNaker} project},
  author    = {Furber, Steve B. and Galluppi, Francesco and Temple, Steve and Plana, Luis A.},
  journal   = {Proceedings of the IEEE},
  volume    = {102},
  number    = {5},
  pages     = {652--665},
  year      = {2014}
}

@article{gonzalez2024spinnaker2,
  title     = {{SpiNNaker2}: A large-scale neuromorphic system for event-based and asynchronous machine learning},
  author    = {Gonzalez, Hector A. and Huang, Jiaxin and Kelber, Florian and Nazeer, Khaleelulla Khan and Langer, Tim and Liu, Chen and Lohrmann, Matthias and Rostami, Amirhossein and Sch{\"o}ne, Mark and Vogginger, Bernhard and Wunderlich, Timo C. and Yan, Yexin and Mayr, Christian},
  journal   = {arXiv preprint arXiv:2401.04491},
  year      = {2024}
}

@article{bittar2022radlif,
  title     = {A surrogate gradient spiking baseline for speech command recognition},
  author    = {Bittar, Alexandre and Garner, Philip N.},
  journal   = {Frontiers in Neuroscience},
  volume    = {16},
  pages     = {865897},
  year      = {2022}
}

@article{fabre2025silif,
  title     = {{SiLIF}: Structured state space model dynamics and parametrization for spiking neural networks},
  author    = {Fabre, Maxime and Dudchenko, Lyubov and Bouhadjar, Younes and Neftci, Emre},
  journal   = {arXiv preprint arXiv:2506.06374},
  year      = {2025}
}

@inproceedings{widrow1960adaptive,
  title={Adaptive switching circuits},
  author={Widrow, Bernard and Hoff, Marcian E.},
  booktitle={1960 IRE WESCON Convention Record, Part 4},
  pages={96--104},
  year={1960}
}

@inproceedings{schlag2021linear,
  title={Linear transformers are secretly fast weight programmers},
  author={Schlag, Imanol and Irie, Kazuki and Schmidhuber, J{\"u}rgen},
  booktitle={International Conference on Machine Learning (ICML)},
  pages={9355--9366},
  year={2021}
}

@inproceedings{shi2026spikeinit,
  title     = {Training Deep Spiking Neural Networks without Normalization},
  author    = {Shi, Xinyu and Yu, Zhaofei},
  booktitle = {International Conference on Machine Learning (ICML)},
  year      = {2026}
}

@inproceedings{ma2026issnn,
  title     = {Intrinsically Stable Spiking Neural Networks: Overcoming the Performance Barrier in the Absence of Batch Normalization},
  author    = {Ma, Ruichen and Zhang, Xiaoyang and Bai, Jian and Qiao, Guanchao and Meng, Liwei and Ning, Ning and Liu, Yang and Hu, Shaogang},
  booktitle = {European Conference on Computer Vision (ECCV)},
  year      = {2026},
  note      = {arXiv:2606.31695}
}

@inproceedings{fang2021plif,
  title     = {Incorporating Learnable Membrane Time Constant to Enhance Learning of Spiking Neural Networks},
  author    = {Fang, Wei and Yu, Zhaofei and Chen, Yanqi and Masquelier, Timoth{\'e}e and Huang, Tiejun and Tian, Yonghong},
  booktitle = {IEEE/CVF International Conference on Computer Vision (ICCV)},
  year      = {2021}
}

@article{williams1992reinforce,
  title   = {Simple Statistical Gradient-Following Algorithms for Connectionist Reinforcement Learning},
  author  = {Williams, Ronald J.},
  journal = {Machine Learning},
  volume  = {8},
  pages   = {229--256},
  year    = {1992}
}

@article{fiete2006gradient,
  title   = {Gradient Learning in Spiking Neural Networks by Dynamic Perturbation of Conductances},
  author  = {Fiete, Ila R. and Seung, H. Sebastian},
  journal = {Physical Review Letters},
  volume  = {97},
  number  = {4},
  pages   = {048104},
  year    = {2006}
}

\newpage
\appendix
\setcounter{figure}{0}
\renewcommand{\thefigure}{A\arabic{figure}}    
\setcounter{table}{0}
\renewcommand{\thetable}{A\arabic{table}}    
\setcounter{algocf}{0}
\renewcommand{\thealgocf}{A\arabic{algocf}}
\setcounter{proposition}{0}
\setcounter{equation}{0}
\renewcommand{\theequation}{A\arabic{equation}}  

\section{Pseudocode}
\label{app:pseudocode}
\begin{algorithm}[h]
\normalsize
\SetAlgoLined
\SetAlCapNameFnt{\normalsize}
\SetAlCapFnt{\normalsize}
\textbf{Input:} spikes from the previous block $\mathbf{s}^{[l-1]}_t\in\{0,1\}^m$ for $t=1,\dots,T$\\
\textbf{Given:} weights $\mathbf{W}\in\mathbb{R}^{n\times m}$ with unit-norm rows, affine $\boldsymbol{\gamma},\mathbf{b}\in\mathbb{R}^{n}$,
decays $\beta=e^{-1/\tau_\text{syn}}$, $\alpha=e^{-1/\tau_u}$, surrogate variance $\sigma^2_{\xi,\text{surr}}$, rate target logit $\rho$\\
\textbf{Initialize:} $\mathbf{p}_\text{op}\in\mathbb{R}^{m}\gets\mathbf{0}$,\quad $\mathbf{u}\in\mathbb{R}^{n}\gets\mathbf{0}$,\quad $\theta\gets\theta_0$,\quad $r^{*}\gets\sigma(\rho)$;\\
\textcolor{blue}{\textbf{Initialize:} $\mathbf{m}_u,\boldsymbol{\sigma}^2_\text{post}\in\mathbb{R}^{n}\gets\mathbf{0}$};\\
\For{$t = 1$ \KwTo $T$}{
    $\mathbf{p}_\text{op}\gets \beta\,\mathbf{p}_\text{op} + p_0\,\mathbf{s}^{[l-1]}[t]$\tcp*{synaptic filter}
    $\mathbf{x}\gets \boldsymbol{\gamma}\odot\left(p_0\tau_\text{syn}\right)^{-1}\mathbf{W}\mathbf{p}_\text{op}+\mathbf{b}$\tcp*{affine transform}
    $\mathbf{u}_\text{ac}\gets \alpha\mathbf{u}_\text{ac} + \mathbf{x}$\tcp*{membrane potential}
    \textcolor{blue}{$\boldsymbol{\mu}_u\gets \alpha\,\mathbf{m}_u+\mathbf{x}$;\quad $\boldsymbol{\sigma}_u^2\gets \alpha^2\boldsymbol{q}^2_u+\sigma^2_{\xi,\text{surr}}$}\tcp*{\textcolor{blue}{pre-reset moments}}
    \textcolor{blue}{$p_\text{s}\gets$ Eq.~\eqref{equ:p_sp};\quad $\partial p_\text{s}/\partial\mu_u\gets$ Eq.~\eqref{equ:grad_p_sp}};\\
    \textcolor{blue}{$\mathbf{m}_u\gets (1-p_\text{s})\boldsymbol{\mu}_u$;\quad $\boldsymbol{\sigma}^2_\text{post}\gets(1-p_\text{s})\boldsymbol{\sigma}_u^2+p_\text{s}(1-p_\text{s})\boldsymbol{\mu}_u^2$}\tcp*{\textcolor{blue}{soft expected reset}}
    $\mathbf{s}^{[l]}_t\gets H\left(\mathbf{u}_\text{ac}-\theta\right)$;\quad $\mathbf{u}_\text{ac}\gets\mathbf{u}_\text{ac}\odot\left(\mathbf{1}-\mathbf{s}^{[l]}_t\right)$\tcp*{spike and hard reset}
    $\varphi\gets\max([\mathbf{s}^{[l]}_{t-1}\odot(\mathbf{1}-\mathbf{s}^{[l]}_t)+(\mathbf{1}-\mathbf{s}^{[l]}_{t-1})\odot\mathbf{s}^{[l]}_t]/2,\varphi_\text{min})$\tcp*{Gain estimate}
    \textbf{Update} $\theta$ using \textbf{Algorithm}~\ref{alg:controller} with $\mathbf{s}^{[l]}_t$ and $\varphi$\\
}
\caption{HomeoLayer variable update. Black lines execute at inference using only addition and multiplication; blue lines evaluate during training to supply closed-form gradients.}
\label{alg:probleaky}
\end{algorithm}
Algorithm~\ref{alg:probleaky} details a single timestep of the HomeoLayer layer, encompassing the synaptic filter, the $\ell_2$-normalized weights, the affine transform, membrane integration, hard reset, the one-bit gain estimate (utilizing $\varphi_{\min}=0$ across every HomeoLayer configuration analyzed in this paper), and the threshold controller call. Black lines execute at inference using only addition and multiplication; blue lines evaluate strictly during training to supply closed-form moments and gradients (Section~\ref{sec:theory}). The rate target enters via its logit $\rho$, which is the sole parameter that the task loss updates through the threshold. 

\begin{algorithm}[h]
\DontPrintSemicolon
\SetKwInOut{Given}{Given}
\SetKwInOut{State}{State}
\SetKw{KwAnd}{and}
\Given{spikes $s_t \in \{0,1\}^{B \times N}$, previous spikes $s_{t-1}$, threshold $\theta$\;
       rate target $\bar r^{*}$, learning rate $\eta_\theta$, pooling axis $A \in \{\textsc{batch}, \textsc{layer}\}$}
\State{ring buffers $\mathcal{R}$ (length $T_\text{w}$), $\mathcal{G}$ (length $T_\text{w}$)}
\BlankLine
\tcc{$\Pi_A(x)=\operatorname{mean}_b x[b,n]\in\mathbb{R}^N$ under \textsc{batch}, one value per neuron;
     $\operatorname{mean}_n x[b,n]\in\mathbb{R}^B$ under \text{layer}, one per sample}
\BlankLine
$\varphi \gets \!\max(\left[s_{t-1}(1-s_t) + (1-s_{t-1})s_t\right]/2,\varphi_{\min})$\;
\uIf{$A = \textsc{batch}$}{
  $\mathcal{G} \gets \mathcal{G} \cup \{\Pi_{\textsc{batch}}(\varphi)\}$,\quad
  $\mathcal{R} \gets \mathcal{R} \cup \{\Pi_{\textsc{batch}}(s_t)\}$
  \tcp*[r]{oldest evicted at $T_\text{w}$}
  $\bar\varphi \gets \operatorname{mean}_t(\mathcal{G})$\quad $\bar r \gets \operatorname{mean}_t(\mathcal{R})$\;
  $\theta \gets \theta + \eta_\theta\,(\bar r - \bar r^{*})\bar\varphi$
    \tcp*[r]{$\theta \in \mathbb{R}^{N}$, per neuron}
}
\Else(\tcp*[h]{$A = \textsc{layer}$}){
  $\mathcal{G} \gets \mathcal{G} \cup \{\Pi_{\textsc{layer}}(\varphi_t)\}$,\quad
  $\mathcal{R} \gets \mathcal{R} \cup \{\Pi_{\textsc{layer}}(s_t)\}$
  \tcp*[r]{oldest evicted at $T_\text{w}$}
  $\bar\varphi \gets \operatorname{mean}_t(\mathcal{G})$\quad $\bar r \gets \operatorname{mean}_t(\mathcal{R})$\;
  $\theta \gets \theta + \eta_\theta\,(\bar r - \bar r^{*})\bar\varphi$
    \tcp*[r]{$\theta \in \mathbb{R}^{B}$, per sample}
}
\caption{One timestep of the threshold controller.}
\label{alg:controller}
\end{algorithm}

Algorithm~\ref{alg:controller} details the threshold controller's internal execution: managing the flip statistic (with its floor), updating the windowed rate and gain ring buffers, and executing the threshold step. The difference between batch and layer pooling lies entirely in the axis over which means are computed, dictating the shape of $\theta$.
\section{Proof of Proposition 1}
\label{app:proof}

The functions $F$ and $\bar\varphi$ are defined as follows in Section~\ref{sec:softmax}.
\[
F(\theta)=\textstyle\frac{1}{N}\sum_{n=1}^{N}\sigma\!\big(k(\mu_{u,n}-\theta)\big)\text{,}\qquad
\bar\varphi(\theta)=\frac{1}{N}\textstyle\sum_{n=1}^{N}k\,\sigma'\!\big(k(\mu_{u,n}-\theta)\big)\text{.}
\]
\begin{proposition}[The layer-pooled fixed point is a normalizer]
Let $N\geq1$, $k>0$, $\boldsymbol{\mu}_u\in\mathbb{R}^{N}$ and $r^{*}\in(0,1)$. Then:
(i) there exists a unique $\theta^{*}\in\mathbb{R}$ with $F(\theta^{*})=r^{*}$, equivalently
$\sum_{n}p_{\text{s},n}(\theta^{*})=Nr^{*}$;
(ii) $\theta^{*}$ is the unique fixed point; and
(iii) $\theta^{*}$ is locally asymptotically stable if $0<\eta_\theta\,\bar\varphi(\theta^{*})^{2}<2$.
\end{proposition}
\begin{proof}
(i) Because $\sigma'(x)=\sigma(x)(1-\sigma(x))>0$ for all $x$, each term of $F$ is continuous and strictly decreasing with $\theta$, and thus so is their mean. As $\theta\to-\infty$, every term tends to $1$, and as $\theta\to+\infty$, every term tends to $0$. Therefore, $F$ maps $\mathbb{R}$ onto $(0,1)$. Since $r^{*}\in(0,1)$, the intermediate value theorem guarantees the existence of a $\theta^{*}$ satisfying $F(\theta^{*})=r^{*}$, and strict monotonicity ensures its uniqueness. Multiplying by $N$ recovers the mass constraint formulation.

(ii) Differentiating $F$ term by term yields $F'(\theta)=-\bar\varphi(\theta)<0$ for all $\theta$. A controller step vanishes if and only if $F(\theta)=r^{*}$, meaning $\theta=\theta^{*}$. For $\theta<\theta^{*}$, monotonicity implies $F(\theta)>r^{*}$, making the update step $\eta_\theta(F(\theta)-r^{*})\bar\varphi(\theta)$ strictly positive. For $\theta>\theta^{*}$, it is strictly negative.

(iii) Let $G(\theta)=\theta+\eta_\theta(F(\theta)-r^{*})\bar\varphi(\theta)$. Then $G'(\theta^{*})=1+\eta_\theta F'(\theta^{*})\bar\varphi(\theta^{*}) + \eta_\theta(F(\theta^{*})-r^{*})\bar\varphi'(\theta^{*})$. Because $F(\theta^{*})=r^{*}$ and $F'=-\bar\varphi$, this simplifies to $G'(\theta^{*})=1-\eta_\theta\,\bar\varphi(\theta^{*})^{2}$. The fixed point is locally asymptotically stable when $|G'(\theta^{*})|<1$, which holds if and only if $0<\eta_\theta\bar\varphi(\theta^{*})^{2}<2$.
\end{proof}

\section{Model architectures and hyperparameters}
\label{app:arch}

\begin{table}[h]
\caption{Input and output dimensions per dataset.}
\label{tab:dims}
\centering
\small
\begin{tabular}{llccc}
\toprule
\textbf{Dataset} & \textbf{Native input} & \textbf{Reduction} & \textbf{Input to the model} & \textbf{Output} \\
\midrule
SHD     & $700$ channels, spikes            & $5{:}1$ channel binning & $140$ & $20$ \\
SSC     & $700$ channels, spikes            & $5{:}1$ channel binning & $140$ & $35$ \\
GSC     & $40$ log-mel bins, analog                 & None                   & $40$  & $35$ \\
N-MNIST & $34\times34\times2$ pixels, spikes & flattened, $5{:}1$ binning & $463$ & $10$ \\
\bottomrule
\end{tabular}
\end{table}

Both architectures are constructed using HomeoLayer as their fundamental spiking block. A block comprises the synaptic filter, $\ell_2$-normalized weights, per-feature affine transform, and a probabilistic LIF neuron governed by the threshold controller. The readout is a non-spiking leaky integrator that outputs time-averaged logits without a threshold. Additionally, no affine transformation applies to the readout. Table~\ref{tab:dims} lists the input and output dimensions for all datasets used in this work.

\textbf{Feedforward (FFSNN).} A baseline architecture consisting of an input block, one hidden block of $700$ spiking neurons, and a readout block, for all datasets. 

\textbf{Attention (AttnSNN).} An input block is followed by two linear attention layers. Each attention layer projects queries, keys, and values via standard linear maps on the synaptic trace (with $\ell_2$-normalized rows), split into $14$ heads of width $50$. Attention operates via a sample-specific fast-weight matrix $A$ updated dynamically via the delta rule. The attention output is delivered to a spiking neuron of width $700$ after Frobenius normalization. Because the projections lack neurons, they lack thresholds and are explicitly exempt from both normalization and homeostasis.

\textbf{Attention layer in detail.} Let $\mathbf{s}[t]\in\{0,1\}^{N}$ be the spikes
entering the layer (of $N(=700)$ neurons) at timestep $t$. Let the number of heads $H=14$, each head is of head dimension $d_\text{H}=50$. The projections, $\mathbf{W}_q, \mathbf{W}_k, \mathbf{W}_v\in\mathbb{R}^{Hd_\text{H}\times N}$, are linear in the spikes, with no bias. The projection matrices are row-wise $\ell_2$-normalized. 
\[
\mathbf{q}[t]=\mathbf{W}_{q}\mathbf{s}[t],\quad \mathbf{k}[t]=\mathbf{W}_{k}\mathbf{s}[t],\quad
\mathbf{v}[t]=\mathbf{W}_{v}\mathbf{s}[t].
\]
Each is reshaped into per-head vectors $\mathbf{q}_h,\mathbf{k}_h,\mathbf{v}_h\in\mathbb{R}^{d_\text{H}}$.
The key and value vectors are low-pass filtered with the same time constant $\tau_\text{syn}$ as for HomeoLayer.
\[
\tilde{\mathbf{k}}_h[t]=\beta\,\tilde{\mathbf{k}}_h[t-1]+\tfrac{1}{\tau_\text{syn}}\mathbf{k}_h[t],\qquad
\tilde{\mathbf{v}}_h[t]=\beta\,\tilde{\mathbf{v}}_h[t-1]+\tfrac{1}{\tau_\text{syn}}\mathbf{v}_h[t],\qquad
\beta=e^{-1/\tau_\text{syn}}.
\]
The fast weight matrix for head $h$, $\mathbf{A}_h\in\mathbb{R}^{d_\text{H}\times d_\text{H}}$, is written by the delta rule without decay,
\[
\mathbf{A}_h[t]=\mathbf{A}_h[t-1]+\eta\,\big(\tilde{\mathbf{v}}_h[t]-\mathbf{A}_h[t-1]\tilde{\mathbf{k}}_h[t]\big)\,\tilde{\mathbf{k}}_h[t]^{\top},\qquad \eta=0.01.
\]
The read applies the normalized fast weight matrix to the current query $\mathbf{q}_h[t]$,
\begin{equation}\label{equ:attn_read}
\mathbf{y}_h[t]=g\,\frac{\mathbf{A}_h[t]\,}{\|\mathbf{A}_h[t]\|_F}\mathbf{q}_h[t],
\end{equation}
where $g$ is a gain that is a learned scalar. The reads from $H$ heads are concatenated, leading to $\mathbf{y}[t]\in\mathbb{R}^{N}$ that works as the drive for the attended neurons.
\[
\mathbf{x}[t]=\boldsymbol{\gamma}\odot\mathbf{y}[t]+\mathbf{b},\qquad
\mathbf{u}[t]=\alpha\mathbf{u}[t-1]+\mathbf{x}[t],\qquad
\mathbf{a}[t]=H\!\left(\mathbf{u}[t]-\theta[t]\right)\in\{0,1\}^{N}.
\]
The attended spikes $\mathbf{a}[t]$ enter a HomeoLayer block with a weight matrix $\mathbf{W}_{o}\in\mathbb{R}^{N\times N}$, resulting in attention output spikes $\mathbf{o}[t]\in\{0,1\}^{N}$. The layer's output is the residual sum
\[
\mathbf{s}^{\text{out}}[t]=\mathbf{o}[t]+\mathbf{s}[t].
\]
Note that this attention operation needs the per-head normalization of $\mathbf{A}_h$ as in
Eq.~\ref{equ:attn_read}, which is a property of this attention design and not of HomeoLayer.

Table~\ref{tab:hparams} details the hyperparameter configurations for all experiments. No dataset-specific tuning, learning rate schedules, weight decay, or gradient clipping were employed.

\begin{table}[tbh]
\caption{Hyperparameters used.}
\label{tab:hparams}
\centering
\small
\begin{tabular}{@{}lll@{}}
\toprule
& \textbf{Setting} & \textbf{Value} \\
\midrule
\multirow{14}{*}{\rotatebox{90}{Shared}}
& Optimizer & Adam, LR $10^{-3}$, $\beta=(0.9, 0.999)$, $\epsilon=10^{-16}$, no weight decay \\
& Batch size & $128$ \\
& No. Epochs & $150$ (SHD), $60$ (SSC, GSC, N-MNIST); best test accuracy reported \\
& No. Seeds & $3$\\
& Time bin & $4$\,ms; clips $700$ / $1000$ / $1000$ / $310$\,ms (SHD / SSC / GSC / N-MNIST) \\
& Input encoding & Low-pass synaptic filter, $\tau_\text{syn}=5$\,ms \\
& Membrane & LIF, $\tau_u=20$\,ms, hard reset to $0$ \\
& Hidden width & $700$ per spiking block \\
& Attention & $2$ layers, $14$ heads of width $50$, delta-rule fast weights with $\eta=0.01$, \\
& Readout & Non-spiking leaky integrator, time-averaged logits \\
& Augmentation & Channel shift $\pm40$ ($\pm2$ on GSC's $40$ mel bins); same-class blend ($p=0.5$) \\
\midrule
\multirow{8}{*}{\rotatebox{90}{HomeoLayer}}
& Weights & $\ell_2$-normalized rows (kernels), no bias \\
& Affine & Per-feature scale $\gamma=1$ and shift $b=0$ at initialization \\
& Gain floor & None ($\varphi_{\min}=0$) \\
& Gradient & Closed-form density at threshold (Eq.~\ref{equ:grad_p_sp}), $\sigma^2_{\xi,\text{surr}}=0.1$, no injected noise \\
& Controller & \text{Layer} pooling (one threshold per sample), window $T_\text{w}=5$\,ms ($1$ step) \\
& Gain & $\eta_\theta=10$, rate from spike counts, gain from one-bit flip statistic \\
& Threshold & Initialized at $1$, reset at the start of every sequence in training and inference \\
& Rate target & Learned ($r^{*}=\sigma(\rho)$), initialized at $0.10$ (hidden) and $0.01$ (input) \\
\midrule
\multirow{6}{*}{\rotatebox{90}{Standard}}
& Surrogate & Boxcar of half-width $0.5$ around the threshold \\
& Weights & Unnormalized, no bias \\
& Threshold & Fixed at $1$ (BNTT, LayerNorm); best of $\{0.25, 0.5, 1\}$ for Fixed-$\theta$ arm \\
& BNTT & \texttt{BatchNorm1d} per timestep per layer, momentum $0.1$, its own $\gamma,\beta$ \\
& LayerNorm & \texttt{LayerNorm} over features per timestep, its own $\gamma,\beta$ \\
& Fixed-$\theta$ arm & No normalization, no affine, no homeostasis \\
\bottomrule
\end{tabular}
\end{table}

\section{Measuring what layer pooling computes}
\label{app:softmax}

\begin{figure}[tbh]
\centering
\includegraphics[width=\textwidth]{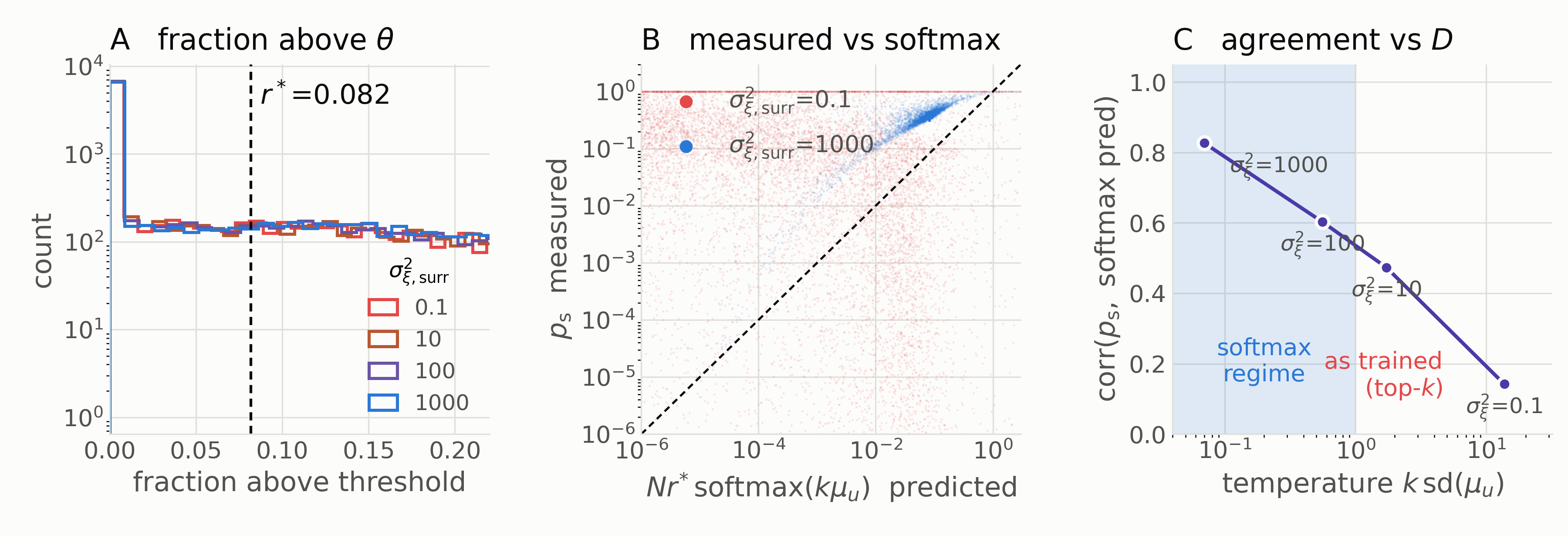}
\caption{Empirical measurements on the attended neurons of the first attention layer (AttnSNN trained on SHD with $\sigma^2_{\xi,\text{surr}}=0.1$}) on a $128$-sample SHD test batch. The surrogate variance $\sigma^2_{\xi,\text{surr}}$ is swept at evaluation across $\{0.1, 10, 100, 1000\}$, which strictly widens the assumed membrane distribution (larger $\sigma_u$) while holding weights, drive, spikes, and thresholds constant. The layer's learned target is $r^{*}=0.082$. 
\textbf{A} Distribution of the fraction of neurons whose mean pre-reset potential $\mu_u$ exceeds the sample-specific threshold, tallied per timestep and sampled over the second half of the sequence. The dashed line indicates the learned fixed-point fraction $r^{*}$. The layer remains silent approximately $60\%$ of the time; during active periods, the active fraction reaches $0.4$ and averages approximately $0.13$, totaling an effective mean of $39$ to $44$ out of $700$ neurons across all timesteps. The variance sweep leaves the raw drive, spikes, and threshold completely unchanged, shifting this histogram only nominally via the propagated mean $\mu_u$. 
\textbf{B} Empirical spiking probability $p_\mathrm{s}$ plotted against the analytic softmax prediction $N r^{*}\,\mathrm{softmax}(k\mu_u)$ on logarithmic axes at the sweep extremes; the dashed line denotes perfect equality. 
\textbf{C} Correlation between the empirical probability and the softmax prediction as a function of the drive spread in noise units, $D=k\,\mathrm{sd}(\mu_u)$ introduced in Section~\ref{sec:softmax}, with the pure softmax regime shaded. In normalized units $(\mu_u-\theta)/\sigma_u$, the transfer link remains an identically graded sigmoid across all temperatures; the sweep exclusively alters the width of this transition band relative to the raw drive spread $\mu_u$. While the trained network natively operates at the hard top-$k$ extreme, modulating this single surrogate variance parameter translates the layer seamlessly across the entire functional family.
\label{fig:topk}
\end{figure}

Section~\ref{sec:softmax} proves that the layer-pooled threshold controller mathematically instantiates a normalizer whose precise behavior is dictated by membrane noise.

\textbf{Trained attention layers operate at the top-$\boldsymbol{k}$ extreme.} Figure~\ref{fig:topk} demonstrates this on the attended neurons of the first attention layer of $700$ neurons (sampled from AttnSNN on an SHD test batch of 128 in size).
In the trained configuration, the drive spread heavily outweighs the membrane noise such that, per
timestep and sample, $\mathrm{sd}(\mu_u)$ has a median of $5.7$ and a mean of $21.7$ against
$\sigma_u$ of $0.6$ to $1.0$, and the median of $D$ over timesteps and samples is $13.7$. Consequently, the mean deviation $|p_\text{s}-\mathbf{1}[\mu_u>\theta]|$ is just $0.019$, and only $9\%$ of neurons occupy the graded probability band. The layer effectively performs a hard selection, activating roughly $39$ of its $700$ neurons. Sweeping the surrogate variance $\sigma_{\xi,\text{surr}}^2$ during evaluation smoothly transitions the layer toward the opposite limit (temperature $13.7 \to 0.1$, expanding the graded band from $9\%$ to $98\%$). Comparing the empirical $p_\text{s}$ against the analytic prediction $N r^{*}\,\mathrm{softmax}(k\mu_u)$ confirms this transition: their correlation rises from $0.14$ at the trained temperature to $0.83$ at the softmax extreme (Figure~\ref{fig:topk}\textbf{C}). 

The attended neurons represent the most extreme case, as the fast-weight read induces a drive spread twenty times larger than the noise. In contrast, standard linear blocks within the same network operate closer to the graded regime ($D \in [3, 7]$), placing a third of their neurons in the graded band, while the input block ($D=4.5$) softly selects $7$ out of $700$ neurons. The homeostatic normalization is therefore not merely a theoretical approximation; it is an intrinsic property across the entire functional family, where the membrane noise organically selects the realized operating point.

\section{Transplanting the threshold controller into adaptive models}
\label{app:transfer}

Because the threshold controller evaluates only binary spikes, it can be transplanted seamlessly into alternative, non-LIF neuron architectures. We demonstrate this by porting it into the official codebases of C-SiLIF \citep{fabre2025silif} and RadLIF \citep{bittar2022radlif}—adaptive-neuron models defining the state-of-the-art on SHD and SSC. We excised their native batch normalization, inserted the HomeoLayer controller (with $\ell_2$ weight normalization), and trained them under their original surrogate gradient pipelines.

\begin{table}[tbh]
\caption{The threshold controller replacing native normalization in published adaptive models. Configurations match the authors' released code across three standard seeds. The baselines were independently reproduced.}
\label{tab:transfer}
\centering
\begin{tabular}{llccc}
\toprule
\textbf{Model} & \textbf{Dataset} & \textbf{Native norm.} & \textbf{Threshold controller} & $\boldsymbol{\Delta}$ \\
\midrule
C-SiLIF     & SHD      & 94.99$\pm$0.61 & 93.63$\pm$0.13 & $-1.4$ \\
C-SiLIF     & SSC      & 79.46$\pm$0.13 & 78.25$\pm$0.12 & $-1.2$ \\
RadLIF      & SSC      & 77.84$\pm$0.69 & 76.75$\pm$0.28 & $-1.1$ \\
\bottomrule
\end{tabular}
\end{table}

\textbf{Interpretation and state retention.} Adaptive models like C-SiLIF and RadLIF regulate their operating points dynamically by construction (via complex state transitions or adaptive subthreshold currents). Because these models learn fine-grained per-neuron heterogeneity, imposing a globally shared firing-rate target mathematically competes with their native dynamics, explaining the minor $1.1$--$1.4\%$ accuracy penalty (Table~\ref{tab:transfer}). 

\section{Sensitivity to fixed thresholds}
\label{app:sensitivity}

Table~\ref{tab:sensitivity} details the accuracy of models trained without normalization or homeostasis across various static thresholds. Fixed thresholds match homeostatic performance only when manually swept and precisely tuned to the dataset. HomeoLayer completely eliminates this hyperparameter sweep by learning the target end-to-end.

\begin{table}[tbh]
\caption{Learning sensitivity to a fixed threshold without homeostasis.}
\label{tab:sensitivity}
\centering
\begin{tabular}{llcccc}
\toprule
\textbf{Dataset} & \textbf{Model} & $\mathbf{\theta{=}0.25}$ & $\mathbf{\theta{=}0.5}$ & $\mathbf{\theta{=}1}$ & \textbf{HomeoLayer} \\
\midrule
SHD    & AttnSNN   & 93.61$\pm$0.66 & 93.55$\pm$0.49 & \textbf{93.71}$\pm$0.88 & 93.95$\pm$0.38 \\
SSC    & AttnSNN   & 69.11$\pm$0.47 & 70.63$\pm$0.21 & \textbf{71.05}$\pm$0.37 & 74.52$\pm$0.42 \\
GSC    & AttnSNN   & 76.87$\pm$0.80 & 81.07$\pm$0.30 & \textbf{82.87}$\pm$0.35 & 86.88$\pm$0.09 \\
SHD    & FFSNN & 87.60$\pm$1.62 & \textbf{90.18$\pm$0.87} & 89.53$\pm$0.08 & 90.39$\pm$0.34 \\
NMNIST & FFSNN & 98.37$\pm$0.15 & 98.52$\pm$0.01 & \textbf{98.63$\pm$0.03} & 98.77$\pm$0.09 \\
\bottomrule
\end{tabular}
\end{table}

\section{Sensitivity to the controller's hyperparameters}
\label{app:sens}

HomeoLayer natively introduces five explicit hyperparameters: the surrogate variance $\sigma^2_{\xi,\text{surr}}$, the threshold controller gain $\eta_\theta$, the initial threshold $\theta_0$, the tracking window $T_\text{w}$, and the initialization of the learned target. Table~\ref{tab:sens} explores the sensitivity of these choices by sweeping each hyperparameter sequentially around the canonical values established in Table~\ref{tab:hparams}. Evaluated on SHD AttnSNN (three seeds per configuration with no applied gain or target floor), the canonical arm achieves $93.95\pm0.38$. 

Remarkably, nearly every setting stabilizes within a single point of the canonical performance: modulating the surrogate variance over two decades, halving or doubling the initial threshold $\theta_0$, expanding the window to five steps, and scaling the target initialization up or down all yield robust accuracies spanning $93.1$ to $94.6$. The sole exception is the controller gain $\eta_\theta$. A highly dampened gain ($\eta_\theta=1$) returns $94.60$, pulling slightly ahead of the canonical arm, whereas an aggressive gain ($\eta_\theta=100$) severely degrades accuracy by $4.5$ points to $89.47$. The controller gain is thus the only hyperparameter that demands rigorous tuning on SHD; however, we strictly maintain the un-tuned canonical value ($\eta_\theta=10$) across all subsequent experiments to preserve cross-evaluation consistency. By comparison, standard normalized networks similarly rely on an untuned hyperparameter of equivalent impact such as the boxcar surrogate half-width.

\begin{table}[h]
\caption{Test accuracy (\%) on SHD AttnSNN when sweeping a single HomeoLayer hyperparameter from its canonical paper value. All results reflect the mean $\pm$ sample standard deviation across three random seeds; $\Delta$ denotes the differential against the canonical $93.95$ baseline.}
\label{tab:sens}
\centering
\small
\begin{tabular}{llccc}
\toprule
\textbf{Hyperparameter} & \textbf{Paper} & \textbf{Swept value} & \textbf{Accuracy} & $\boldsymbol{\Delta}$ \\
\midrule
Surrogate variance $\sigma^2_{\xi,\text{surr}}$ & $0.1$ & $0.01$ & $93.54\pm0.51$ & $-0.41$ \\
 &  & $1$ & $94.51\pm0.35$ & $+0.56$ \\
Controller gain $\eta_\theta$ & $10$ & $1$ & $94.60\pm0.50$ & $+0.65$ \\
 &  & $100$ & $89.47\pm0.47$ & $-4.48$ \\
Initial threshold $\theta_0$& $1$ & $0.5$ & $94.13\pm0.18$ & $+0.18$ \\
 &  & $2$ & $93.63\pm0.55$ & $-0.32$ \\
Window $T_\text{w}$ & $1$ step & $5$ steps & $94.05\pm0.41$ & $+0.10$ \\
Target init.\ (hidden / input) & $0.10$ / $0.01$ & $0.05$ / $0.005$ & $93.11\pm0.73$ & $-0.84$ \\
 &  & $0.20$ / $0.02$ & $93.70\pm0.48$ & $-0.25$ \\
\bottomrule
\end{tabular}
\end{table}

\section{HomeoLayer in a convolutional event-vision network}
\label{app:gesture}

To explicitly validate the threshold controller beyond the canonical structures and long time-horizons of the main text, we integrate HomeoLayer into a published feedforward convolutional network evaluating DVS-Gesture via aggressive frame binning \citep{fang2021plif}. The reference SpikingJelly architecture cascades five blocks of $3{\times}3$ convolution ($128$ channels), BatchNorm2d, LIF neurons, and max-pooling, terminated by two spiking fully-connected layers ($512$ and $110$ units) mapping into a voting readout. Following the library's exact recipe, this stack is trained for $64$ epochs across an exceptionally tight temporal horizon ($T{=}16$ equal-event frames), utilizing a batch size of $16$ and the Adam optimizer (LR $10^{-3}$ with a cosine schedule). 

For the HomeoLayer configuration, every instance of BatchNorm is excised. Each LIF neuron is subsequently paired with a layer-pooled threshold controller (one threshold per sample, target $0.10$, gain $10$, window one step). We explicitly $\ell_2$-normalize the weight rows of the fully connected layers and lower the initial threshold to $\theta_0=0.3$. This lower initialization is crucial: standard fully-connected layers in this library generate near-silent initializations (drive standard deviations spanning just $0.03$ to $0.30$ against a rigid unit threshold). Because a $16$-step horizon grants the controller insufficient runway to aggressively ramp a threshold downward from $1.0$, lowering $\theta_0$ places the layer inside the responsive band immediately, allowing the controller to effortlessly pin it there. All other parameters, including the underlying surrogate, are inherited verbatim from the library default.

Table~\ref{tab:gesture} reports accuracy across three seeds over two distinct framings of the data: the library's native split ($1{,}176$ train / $288$ test samples, sliced strictly by event count) and the standard \texttt{tonic} loader split ($1{,}077$ train / $264$ test samples). Under the library's native split, HomeoLayer achieves $95.14\pm0.92\%$ against BatchNorm's $94.10\pm0.60\%$; under the \texttt{tonic} split, it achieves $94.01\pm1.25\%$ against BatchNorm's $93.75\pm1.03\%$. These results confirm that the threshold controller achieves robust parity (and even pulls slightly ahead by $+1.04$ and $+0.26$ points) despite operating within a heavily truncated, $16$-step vision context.

\begin{table}[h]
\caption{Test accuracy (\%) of SpikingJelly's DVS-Gesture convolutional network evaluated at a tight $T{=}16$ horizon. The table compares the architecture utilizing its native BatchNorm layers against a version where every BatchNorm is replaced by a HomeoLayer controller. All values report the mean over three random seeds.}
\label{tab:gesture}
\centering
\begin{tabular}{lccc}
\toprule
\textbf{Data split}& \textbf{BatchNorm (library)} & \textbf{HomeoLayer controller} & $\boldsymbol{\Delta}$ \\
\midrule
library loader, $1{,}176$ / $288$ & $94.10\pm0.60$ & $95.14\pm0.92$ & $+1.04$ \\
\texttt{tonic} loader, $1{,}077$ / $264$ & $93.75\pm1.03$ & $94.01\pm1.25$ & $+0.26$ \\
\bottomrule
\end{tabular}
\end{table}

\textbf{Minimum temporal horizon. To establish the boundary where the dynamic threshold control breaks down, we evaluate the library-split configuration across $T\in\{2,4,8,16,32\}$ frames per recording, holding all else constant (Table~\ref{tab:gesture_T}). While both methods lose accuracy as temporal resolution coarsens, their relative performance diverges. The controller outperforms BatchNorm at $T{=}16$ and achieves parity at $T{=}32$ (within the seed spread), but trails BatchNorm by approximately two points at $T{=}4$ and $T{=}8$. At the extreme limit of $T{=}2$---where the threshold receives only a single corrective update---both methods converge at a heavily degraded baseline (an $8$-point drop). Therefore, in this architecture, the controller demands a minimum horizon of $T{\approx}16$ steps. With only $4$ to $8$ corrections per sequence, the controller lacks the temporal runway needed to dynamically ramp to the optimal operating point that BatchNorm statically guarantees from the very first step via frozen statistics.
}

\begin{table}[h]
\caption{DVS-Gesture test accuracy (\%) against the number of frames $T$. All values report the mean over three random seeds.}
\label{tab:gesture_T}
\centering
\begin{tabular}{cccc}
\toprule
$\boldsymbol{T}$ & \textbf{BatchNorm (library)} & \textbf{HomeoLayer controller} & $\boldsymbol{\Delta}$ \\
\midrule
2 & $85.88\pm1.31$ & $85.77\pm1.84$ & $-0.12$ \\
4 & $89.58\pm0.60$ & $87.38\pm1.22$ & $-2.20$ \\
8 & $92.25\pm0.72$ & $89.93\pm1.39$ & $-2.32$ \\
16 & $94.10\pm0.60$ & $95.14\pm0.92$ & $+1.04$ \\
32 & $95.72\pm0.53$ & $95.37\pm0.20$ & $-0.34$ \\
\bottomrule
\end{tabular}
\end{table}

\section{Preliminary result without backpropagation}
\label{app:local}

While spatial normalization techniques that require batch-aggregated statistics are fundamentally incompatible with online and local learning paradigms, a threshold controller that evaluates purely off binary spikes is inherently hardware-friendly. To explore this, we bypassed network backpropagation entirely, training the feedforward HomeoLayer model on SHD via a three-factor local rule belonging to the node-perturbation family \citep{williams1992reinforce,fiete2006gradient}. 

During each trial, every hidden neuron receives a random scalar offset ($\pm c$) applied to its drive and held constant across the temporal sequence. The network executes two complete forward passes—one with the $+c$ offset and one with the $-c$ offset. The difference in the resulting per-sample losses is divided by $2c$ and globally broadcast to the layer. Every synapse then locally computes its own weight update using this scalar, its specific neuron's offset sign, and a local eligibility trace (the presynaptic sequence trace weighted by the neuron's density at threshold). This approach requires exactly zero per-timestep state (storing only weights and two scalars per neuron) and explicitly avoids batch statistics. 

\begin{algorithm}[h]
\caption{Backpropagation-free training by drive perturbation with local eligibility, one minibatch.
For sample $b$ and spiking block $l$: $\mathbf{u}_t$ is the presynaptic trace, $\boldsymbol{\varphi}_t$ the
density at threshold that the controller already computes, $\boldsymbol{\Delta}_{b,l}\in\{-1,+1\}^{N_l}$
a random sign vector, $c$ the offset, $\mathcal{L}_b$ the sample's loss. Nothing is propagated
backward through time or through layers.}
\label{alg:local}
\tcp{(a) one learning signal per sequence}
\For{each of $K$ draws}{
  draw $\boldsymbol{\Delta}_{b,l}$; run the sequence twice, the drive of every neuron of block $l$ offset by $+c\boldsymbol{\Delta}_{b,l}$ and by $-c\boldsymbol{\Delta}_{b,l}$\;
  $s_b\gets(\mathcal{L}^{+}_b-\mathcal{L}^{-}_b)/2c$\tcp*{one scalar per sample, broadcast to every neuron}
  $\boldsymbol{\delta}_{b,l}\mathrel{+}=s_b\,\boldsymbol{\Delta}_{b,l}/K$\tcp*{a neuron's share: the scalar times its own sign}
}
run the sequence once more, accumulating step by step $\mathbf{E}_{b,l}\mathrel{+}=\boldsymbol{\varphi}_{b,l,t}\mathbf{u}_{b,l,t}^{\top}$ and $\boldsymbol{\Phi}_{b,l}\mathrel{+}=\boldsymbol{\varphi}_{b,l,t}$\;
$\Delta\mathbf{W}_l\gets\frac{1}{B}\sum_b\mathrm{diag}\!\big(\boldsymbol{\delta}_{b,l}/\boldsymbol{\Phi}_{b,l}\big)\,\mathbf{E}_{b,l}$\tcp*{each neuron: its signal times its own eligibility}
\tcp{(b) a learning signal at every step}
run the clean sequence and the $2K$ offset sequences in lockstep, accumulating $\mathbf{E}_{b,l}$ and $\boldsymbol{\Phi}_{b,l}$ as above\;
\For{every step $t\ge t_0$}{
  $s_{b,t}\gets(\mathcal{L}^{+}_{b,t}-\mathcal{L}^{-}_{b,t})/2c$ from the running readout of the offset copies, averaged over the $K$ draws\;
  $\Delta\mathbf{W}_l\mathrel{+}=\frac{1}{B\,T'}\sum_b\mathrm{diag}\!\big(s_{b,t}\boldsymbol{\Delta}_{b,l}/\boldsymbol{\Phi}_{b,l}\big)\,\mathbf{E}_{b,l}$\tcp*{this step's update}
}
\end{algorithm}

Table~\ref{tab:local} evaluates this local perturbation rule against the exact closed-form gradient reported in the main text. As a control baseline, we also evaluate the same local rule on a network where the threshold controller is disabled and the threshold is statically pinned to its optimal fixed value (Table~\ref{tab:sensitivity}). Utilizing just four perturbation draws per batch ($K=4$), the local rule on HomeoLayer achieves an impressive $87.12\pm0.97\%$ (trailing the closed-form $90.39\%$ by roughly three points). Conversely, running this exact same local rule on the rigid fixed-threshold model collapses to $74.46\pm1.96\%$ and $71.39\pm2.19\%$ for $\theta=1$ and $\theta=0.5$, respectively. The homeostatic controller is the critical enabler here: it guarantees that every layer remains functionally responsive, ensuring that a micro-perturbation effectively influences the macroscopic output—a dynamic that rigid fixed thresholds systematically fail to support.


\begin{table}[h]
\caption{Test accuracy (\%) of the SHD feedforward model trained strictly via local drive perturbation ($K$ draws per batch without backpropagation) against the closed-form gradient baseline. Values are reported across three random seeds unless otherwise noted.}
\label{tab:local}
\centering
\begin{tabular}{lccc}
\toprule
& \textbf{Closed-form} & \multicolumn{2}{c}{\textbf{Perturbation-based update}} \\
\cmidrule(lr){3-4}
& \textbf{gradient} & \textbf{per sequence} & \textbf{per timestep} \\
\midrule
HomeoLayer                 & $90.39\pm0.34$ & $87.12\pm0.97$ & $82.86\pm1.42$ \\
Fixed threshold $\theta{=}1$   & $89.53\pm0.08$ & $74.46\pm1.96$ & $58.46\pm1.19$ \\
Fixed threshold $\theta{=}0.5$ & $90.18\pm0.87$ & $71.39\pm2.19$ & $54.82\pm2.00$ \\
\bottomrule
\end{tabular}
\end{table}

\section{Operation count of the controller at inference}
\label{app:ops}

While we have not deployed HomeoLayer on physical neuromorphic silicon, we can explicitly quantify the low-level primitives the controller demands per layer, per timestep. Under the \textsc{layer}-pooled paradigm, the controller requires exactly: (i) an aggregation of spikes emitted by the entire layer, (ii) an aggregation of neurons whose spiking state flipped between adjacent timesteps, (iii) one single scalar update evaluation ($\theta\leftarrow\theta+\eta_\theta(\bar r-r^{*})\bar\varphi$) requiring only six additions/multiplications after scaling by $1/N$, and (iv) a global broadcast of this new scalar threshold to the layer. Crucially, the two layer-wide aggregations are fundamentally \emph{event-driven}: a standard on-chip accumulator mapping the layer's spike bus requires exactly one synaptic accumulation per emitted spike and one per bit flip (costing precisely one bit of memory per neuron). At a batch size of one (online inference), the entire layer-pooled threshold state condenses down to a single physical hardware register.

By contrast, evaluating folded time-invariant BatchNorm necessitates one dense bias addition per neuron per timestep, regardless of sparsity. The HomeoLayer affine transform incurs this exact same dense cost. However, folded BNTT incurs this dense cost while additionally mandating a rigid, memory-bound fetch of $2N$ discrete scale-and-shift values at every individual timestep. Furthermore, LayerNorm permanently avoids folding, forcing $N$ dense reads, the computation of an explicit mean and variance, and the execution of a computationally hostile floating-point square root and division at every timestep. 

Table~\ref{tab:ops} tracks these execution costs dynamically across the hidden layers of the trained canonical models. Driven strictly by sparsity, the homeostatic controller's event-driven aggregations demand between $13\%$ to $31\%$ of the baseline computational load required by dense bias additions, elegantly scaling inference costs down in tandem with network quiescence.

\begin{table}[h]
\caption{Empirical event counts consumed by the layer-pooled controller per timestep (summed across $N$ hidden neurons) compared against the $N$ dense bias additions demanded by a theoretically optimal folded normalizer.}
\label{tab:ops}
\centering
\small
\begin{tabular}{llcccccc}
\toprule
\textbf{Dataset} & \textbf{Model} & $N$ & \textbf{Spikes} & \textbf{Flips} & \textbf{Controller events} & \textbf{Dense adds} & \textbf{Ratio} \\
\midrule
SHD & AttnSNN & 3500 & 345 & 249 & 594 & 3500 & 0.17 \\
SSC & AttnSNN & 3500 & 255 & 238 & 494 & 3500 & 0.14 \\
GSC & AttnSNN & 3500 & 332 & 287 & 620 & 3500 & 0.18 \\
SHD & FFSNN & 1400 & 243 & 195 & 437 & 1400 & 0.31 \\
NMNIST & FFSNN & 1400 & 91 & 86 & 177 & 1400 & 0.13 \\
\bottomrule
\end{tabular}
\end{table}

\section{Learned rate targets}
\label{app:targets}

Every HomeoLayer block learns exactly one rate target $r^{*}=\sigma(\rho)$, statically initialized to $0.10$ in deep hidden layers and tightly constrained to $0.01$ at the input layer. Table~\ref{tab:targets} tracks the final values these targets learn dynamically. Rather than anchoring near initialization, the learned targets structurally adapt to the network's processing demands: input blocks on highly complex datasets securely ground themselves near zero, while the final output block scales dramatically to $0.3$ on SSC and peaks at $0.5$ on GSC. Functionally, targets within a single network can dynamically separate by over two full orders of magnitude based entirely on the backpropagated task gradients. 

To quantify the necessity of allowing targets to diverge per-layer, Table~\ref{tab:targets_shared} evaluates identically configured models that are artificially constrained to a single, globally shared static target ($0.10$ for hidden blocks, $0.01$ for input blocks, all held frozen). Remarkably, this rigid constraint yields no performance degradation across any dataset, even on SSC and GSC where the natively learned targets diverged most aggressively. In fact, the manually fixed targets edge ahead by $0.2$ to $0.7$ points. This reveals that the precise numerical value of the learned target is not what ultimately drives macroscopic accuracy; rather, the mechanism merely eliminates the human burden of tuning the value. 

Crucially, because the target constraint operates strictly as a macroscopic \textit{layer} average under \textsc{layer} pooling, individual neurons retain deep heterogeneity set by their own affine scales and synaptic weights. For instance, in the first attention layer of the trained SHD model (global target $r^*=0.082$), the 10th-to-90th percentile bounds of individual neuron firing rates span from $0.06$ to $0.25$ (coefficient of variation $0.57$). In the subsequent projection layers, up to $19\%$ of the neurons remain entirely silent while others routinely fire above $0.4$; the layer-pooled controller explicitly preserves this rich internal heterogeneity.

Finally, it is critical to note that because the threshold brutally hard-resets at the start of every sequence (placing the controller in a continuous dynamic transient), the empirical firing rate the layer actually generates systematically differs from the mathematical target it is chasing (e.g., actual hidden rates measure $0.07$ to $0.17$; see Appendix~\ref{app:ops}). The target strictly serves as the orienting vector, defining the steepness and direction of the threshold ramp within the temporal sequence. While extending this paradigm to per-neuron target vectors (costing $N$ parameters per layer) is a natural extension under \textsc{batch} pooling, such extreme granularity falls outside the scope of this investigation.

\begin{table}[h]
\caption{Final learned rate targets $r^{*}$ distributed per layer (mean $\pm$ sample standard deviation across three random seeds). The targets initialize at $0.01$ for the input block and $0.10$ for all deeper blocks.}
\label{tab:targets}
\centering
\resizebox{\columnwidth}{!}{%
\begin{tabular}{llccccc}
\toprule
\textbf{Dataset} & \textbf{Model} & \textbf{Input} & \textbf{Attn.\ 1 / Hidden} & \textbf{Out 1} & \textbf{Attn.\ 2} & \textbf{Out 2}\\
\midrule
SHD & AttnSNN & $0.0087\pm0.0000$ & $0.082\pm0.000$ & $0.090\pm0.001$ & $0.075\pm0.002$ & $0.112\pm0.005$ \\
SSC & AttnSNN & $0.0033\pm0.0002$ & $0.101\pm0.008$ & $0.133\pm0.013$ & $0.073\pm0.005$ & $0.307\pm0.032$ \\
GSC & AttnSNN & $0.0000\pm0.0001$ & $0.098\pm0.004$ & $0.080\pm0.003$ & $0.115\pm0.003$ & $0.536\pm0.080$ \\
SHD & FFSNN & $0.074\pm0.020$ & $0.168\pm0.002$ & -- & -- & -- \\
NMNIST & FFSNN & $0.0057\pm0.0003$ & $0.141\pm0.006$ & -- & -- & -- \\
\bottomrule
\end{tabular}%
}
\end{table}

\begin{table}[h]
\caption{Performance impact of evaluating natively learned per-layer targets against a rigid, un-trained shared target ($0.10$ for hidden blocks, $0.01$ for input blocks) on AttnSNN. Values denote test accuracy (\%) across three random seeds.}
\label{tab:targets_shared}
\centering
\begin{tabular}{lccc}
\toprule
\textbf{Dataset} & \textbf{Learned per-layer targets} & \textbf{One shared static target} & $\mathbf{\Delta}$ \\
\midrule
SHD & $93.95\pm0.38$ & $94.15\pm0.14$ & $+0.20$ \\
SSC & $74.52\pm0.42$ & $75.01\pm0.26$ & $+0.49$ \\
GSC & $86.88\pm0.09$ & $87.53\pm0.16$ & $+0.65$ \\
\bottomrule
\end{tabular}
\end{table}

\end{document}